%% file: main.tex
\documentclass{article}
\usepackage[T1]{fontenc}

\usepackage{microtype}
\usepackage{graphicx}
\usepackage{subcaption}
\usepackage{booktabs}
\usepackage{hyperref}

\usepackage[preprint]{icml2027}
\usepackage{amsmath}
\usepackage{amssymb}
\usepackage{mathtools}
\usepackage{amsthm}
\usepackage[capitalize,noabbrev]{cleveref}
\input{macros}

\icmltitlerunning{PEAR-Go: Learning to Use Robots Efficiently}

\begin{document}

\twocolumn[
  \icmltitle{PEAR-Go: Learning to Use Robots Efficiently}
  \icmlsetsymbol{equal}{*}
  \icmlsetsymbol{corresponding}{$\dagger$}
  \begin{icmlauthorlist}
    \icmlauthor{Zigeng Chen}{equal,nus}
    \icmlauthor{Zhenxiong Tan}{equal,nus}
    \icmlauthor{Ruonan Yu}{equal,nus}
    \icmlauthor{Xinchao Wang}{corresponding,nus}
  \end{icmlauthorlist}
  \ificmlshowauthors
    {\centering\vskip 0.08in\small\definecolor{codelink}{HTML}{EC008C}\hypersetup{urlcolor=codelink}\renewcommand{\UrlFont}{\ttfamily\bfseries}\url{https://github.com/czg1225/PEAR-Go}\par}
  \fi
  \icmlaffiliation{nus}{National University of Singapore}
  \icmlcorrespondingauthor{Xinchao Wang}{\mbox{xinchao@nus.edu.sg}}
  \icmlkeywords{reinforcement learning, robot-use agents, training efficiency}
  \vskip 0.26in
  {\centering
  \includegraphics[width=\textwidth]{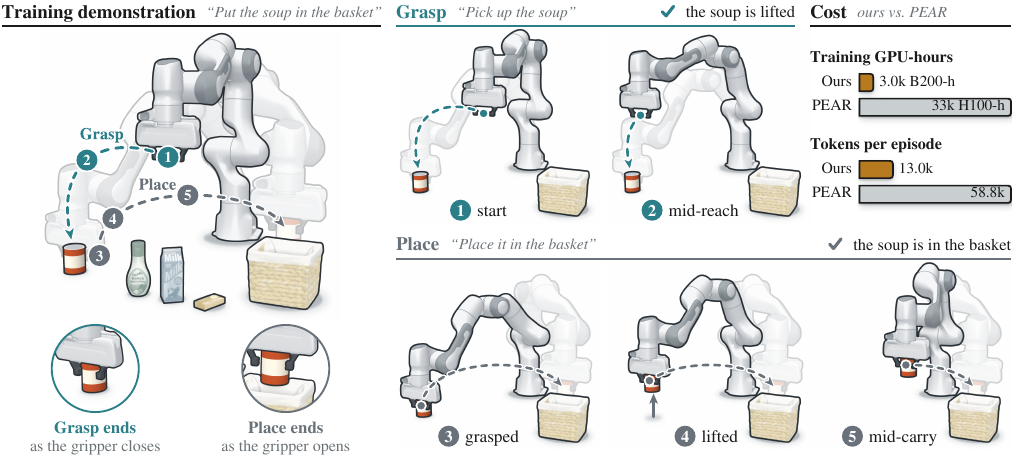}
  \captionof{figure}{\textbf{Atomic-Task Training splits a demonstration into atomic tasks along its trajectory.}
  The trajectory is cut at each gripper action, and each subtask becomes an atomic task with its own instruction and success check (\checkmark).
  States along each subtask (1--5) serve as start states, so the policy can practice placing without grasping first.
  It never trains on demonstrated actions.
  \emph{Top right:} training GPU-hours and generated tokens per LIBERO episode for \methodname{} (ours) and PEAR~\citep{tang2026training}.
  The scenes are schematic.}
  \label{fig:atomic}
  }
  \vskip 0.2in
]

\printAffiliationsAndNotice{\raggedright\icmlEqualContribution\textsuperscript{$\dagger$}Corresponding author }

\begin{abstract}
\input{sections/abstract}
\end{abstract}

\begin{figure*}[t]
  \centering
  \includegraphics[width=0.9\textwidth]{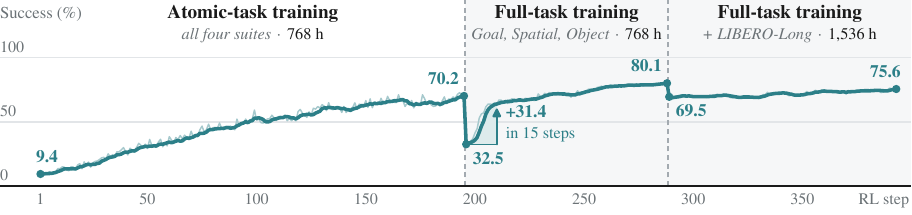}
  \caption{\textbf{\methodname{} trains from atomic tasks to full tasks.}
  We first train on atomic tasks, then on full tasks from three suites, and finally add long-horizon tasks.
  After atomic-task training, full-task success rises by 31.4 points in 15 steps (shaded), while PEAR, trained directly on full tasks, takes about 70 steps~\citep{tang2026training}.
  Success drops at the dashed lines as harder tasks are added.
  Curves average training rollouts equally over tasks, per step (pale) and over 5 steps (bold); hours are approximate B200 GPU-hours.}
  \label{fig:training}
\end{figure*}

\vspace{-22pt}
\input{sections/introduction}

\input{sections/rethinking}
\input{sections/method}
\input{sections/experiments}
\input{sections/related_work}
\input{sections/limitations}
\input{sections/conclusion}

\input{sections/impact}

\bibliographystyle{icml2027}
\bibliography{references}

\newpage
\appendix
\onecolumn
\input{sections/appendix}

\end{document}

%% file: macros.tex
\newcommand{\methodname}{\mbox{PEAR-Go}}

\usepackage{colortbl}
\usepackage{tabularx}
\usepackage{tikz}
\definecolor{oursrow}{HTML}{E6F0F1}
\newcommand{\benchsize}[1]{\raisebox{\dimexpr\aboverulesep+\belowrulesep+\cmidrulewidth}[0pt][0pt]{\textcolor{black!55}{\footnotesize #1}}}
\newcommand{\baserule}{\arrayrulecolor{black!40}\cmidrule[0.3pt]{2-9}\arrayrulecolor{black}}
\definecolor{oursteal}{HTML}{2C7F88}
\newcommand{\vs}[1]{\hspace{0.35em}\textcolor{oursteal}{\footnotesize #1}}
\newcommand{\novs}[1]{\phantom{\vs{#1}}}

\theoremstyle{plain}

\theoremstyle{definition}

\newif\ifshownotes
\shownotestrue
\usepackage{tikz}
\usepackage{zref-savepos,zref-abspage}
\usepackage{CJKutf8}
\makeatletter
\zref@addprop{savepos}{abspage}
\newdimen\rn@colx
\newdimen\rn@width
\def\rn@total{0}%
\AtBeginDocument{%
  \rn@colx=\dimexpr 1in + \oddsidemargin + \textwidth + \marginparsep\relax
  \ifshownotes\ifnum\rn@total>\z@ \setlength{\pdfpagewidth}{11.4in}\fi\fi}
\newcommand\rn@draw[5]{%
  \put(0,0){\begin{tikzpicture}[overlay]
    \fill[#2] (#3, #4) circle (0.9pt);
    \draw[#2!60, line width=0.35pt, densely dotted]
      (#3, #4-1.5pt) -- (\rn@colx-4pt, #4-1.5pt) -- (\rn@colx, #5-5pt);
    \node[anchor=north west, inner sep=2.5pt, fill=#2!6, draw=#2!55, line width=0.4pt,
          rounded corners=1.5pt] at (\rn@colx, #5) {\usebox#1};
  \end{tikzpicture}}}
\ExplSyntaxOn
\int_new:N \g__rn_int
\seq_new:N \l__rn_seq
\dim_new:N \l__rn_bottom_dim
\dim_new:N \l__rn_top_dim
\box_new:N \l__rn_box
\tl_new:N \l__rn_colour_tl
\cs_new_protected:Npn \__rn_note:nnn #1#2#3
  {
    \legacy_if:nT { shownotes }
      {
        \int_gincr:N \g__rn_int
        \tl_gclear_new:c { g__rn_ \int_use:N \g__rn_int _tl }
        \tl_gset:cn { g__rn_ \int_use:N \g__rn_int _tl } { {#1} {#2} {#3} }
        \exp_args:Nx \zsavepos { rn- \int_use:N \g__rn_int }
      }
  }
\cs_new_protected:Npn \__rn_typeset:nnn #1#2#3
  {
    \tl_set:Nn \l__rn_colour_tl {#2}
    \hbox_set:Nn \l__rn_box
      {
        \parbox[t]{ \dimexpr \rn@width - 5pt \relax }
          {
            \raggedright \sffamily \fontsize{7}{8.6} \selectfont
            { \color{#2} \bfseries #1 } \enspace \begin{CJK}{UTF8}{gbsn} #3 \end{CJK}
          }
      }
  }
\cs_new_protected:Npn \__rn_page:
  {
    \seq_clear:N \l__rn_seq
    \int_step_inline:nn { \g__rn_int }
      {
        \zref@ifrefundefined { rn-##1 } { }
          {
            \int_compare:nNnT { \zref@extract { rn-##1 } { abspage } } = { \ReadonlyShipoutCounter }
              { \seq_put_right:Nn \l__rn_seq {##1} }
          }
      }
    \seq_sort:Nn \l__rn_seq
      {
        \int_compare:nNnTF { \zref@extract { rn-##1 } { posy } } < { \zref@extract { rn-##2 } { posy } }
          { \sort_return_swapped: } { \sort_return_same: }
      }
    \dim_set:Nn \l__rn_bottom_dim { 0pt }
    \seq_map_inline:Nn \l__rn_seq
      {
        \exp_last_unbraced:Nv \__rn_typeset:nnn { g__rn_ ##1 _tl }
        \dim_set:Nn \l__rn_top_dim
          {
            \dim_min:nn
              { \zref@extract { rn-##1 } { posy } sp - \pdfpageheight + 7pt }
              { \l__rn_bottom_dim - 3pt }
          }
        \dim_set:Nn \l__rn_bottom_dim
          { \l__rn_top_dim - \box_ht:N \l__rn_box - \box_dp:N \l__rn_box - 5pt }
        \tl_set:cx { l__rn_top_ ##1 _tl } { \dim_use:N \l__rn_top_dim }
        \tl_set:cx { l__rn_size_ ##1 _tl } { \dim_eval:n { \l__rn_top_dim - \l__rn_bottom_dim } }
      }
    \dim_set:Nn \l__rn_bottom_dim { 8pt - \pdfpageheight }
    \seq_reverse:N \l__rn_seq
    \seq_map_inline:Nn \l__rn_seq
      {
        \dim_set:Nn \l__rn_top_dim
          {
            \dim_max:nn
              { \tl_use:c { l__rn_top_ ##1 _tl } }
              { \l__rn_bottom_dim + \tl_use:c { l__rn_size_ ##1 _tl } }
          }
        \tl_set:cx { l__rn_top_ ##1 _tl } { \dim_use:N \l__rn_top_dim }
        \dim_set:Nn \l__rn_bottom_dim { \l__rn_top_dim + 3pt }
      }
    \seq_reverse:N \l__rn_seq
    \seq_map_inline:Nn \l__rn_seq
      {
        \exp_last_unbraced:Nv \__rn_typeset:nnn { g__rn_ ##1 _tl }
        \use:x
          {
            \exp_not:N \rn@draw { \exp_not:N \l__rn_box } { \l__rn_colour_tl }
              { \dim_eval:n { \zref@extract { rn-##1 } { posx } sp } }
              { \dim_eval:n { \zref@extract { rn-##1 } { posy } sp - \pdfpageheight } }
              { \tl_use:c { l__rn_top_ ##1 _tl } }
          }
      }
  }
\legacy_if:nT { shownotes } { \AddToHook { shipout/foreground } { \__rn_page: } }
\AtEndDocument { \iow_now:Nx \@auxout { \gdef \exp_not:N \rn@total { \int_use:N \g__rn_int } } }
\cs_set_eq:NN \rn@record \__rn_note:nnn
\ExplSyntaxOff
\newskip\rn@skip
\newcommand{\rn@note}[3]{%
  \rn@skip\z@ \ifhmode\rn@skip\lastskip\fi
  \rn@record{#1}{#2}{#3}%
  \ifdim\rn@skip>\z@\expandafter\ignorespaces\fi}
\newcommand{\zt}[1]{\rn@note{ZT}{magenta!80!black}{#1}}
\newcommand{\ztc}[1]{\rn@note{ZT's Claude}{magenta!80!black}{#1}}
\newcommand{\zg}[1]{\rn@note{ZG}{blue!75!black}{#1}}
\newcommand{\ry}[1]{\rn@note{RY}{orange!85!black}{#1}}
\makeatother

%% file: sections/abstract.tex
Robot-use agents (RUAs) control robots with general-purpose reasoning models.
Reinforcement learning with a binary success reward trains them well but at a high cost.
We trace this cost to two limitations of the binary reward.
It cannot separate failures that nearly succeed from those that make no progress.
Nor can it separate successes with brief reasoning from those with long reasoning.
To address both limitations, we propose \textbf{\methodname{}}, an efficient post-training method that improves RUA capabilities while substantially reducing training costs.
Specifically, \emph{Atomic-Task Training} addresses the first limitation by splitting demonstrations into short and verifiable tasks.
The \emph{Thinking Allowance Reward} addresses the second by discounting a success only for thinking beyond a per-turn allowance.
At inference, we propose \emph{Action-aware Context Dropping} to keep the context short by removing the reasoning and images of finished subtasks.
On LIBERO, \methodname{} reduces training costs by over 80\% and inference token costs by 78\%, while improving success rates from 73.4\% to 76.5\%.
On the zero-shot RoboLab benchmark, it reduces inference token costs by 80\% while improving success rates from 20.4\% to 26.8\%.

%% file: sections/introduction.tex
\section{Introduction}
\label{sec:introduction}

A robot-use agent (RUA) uses a general-purpose reasoning model to control a robot~\citep{zhang2026unexpected,chu2026openrua,lu2026aspire}.
Unlike vision-language-action policies~\citep{kim2024openvla,black2024pi_0,intelligence2025pi_,brohan2023rt}, the model has no action head and describes each action in text after reasoning in language.
Recently, several works train RUAs with reinforcement learning (RL) in simulation~\citep{si2026fewer,pikus2026pretraining,liu2026agenticroborl,li2026neso,li2026roboharness,tang2026training}.
In particular, PEAR~\citep{tang2026training} shows that binary task-success rewards, similar to those in RL with verifiable rewards for language models~\citep{shao2024deepseekmath,guo2025deepseek,yu2026dapo,team2025kimi}, can transform a model without embodied training into a capable robot policy.
However, this approach incurs prohibitive training costs.
Training Qwen3.8-27B~\citep{team2026qwen3} on just 2,000 LIBERO initial states requires 33k GPU-hours on 256 H100 GPUs.

Training cost is determined by rollout efficiency.
It depends on how many rollouts are needed to obtain a learning signal and on how much each rollout costs.
We find that the binary reward hurts both.
It gives the same score to every failed attempt and the same score to every successful one, which leads to two limitations.
First, it cannot separate an attempt that nearly succeeds from one that makes no progress, so it wastes many rollouts.
Second, it cannot separate brief and necessary reasoning from long and redundant reasoning in successful attempts, so each rollout grows more expensive.
To address both limitations, we propose \textbf{\methodname{}}, which keeps the reward simple and verifiable.

The first limitation matters most at the start of training, when almost every attempt fails.
Group-based policy optimization learns only from groups that contain both a success and a failure~\citep{shao2024deepseekmath,yu2026dapo}.
As a result, 88\% of groups are discarded at the first training step, even when some attempts make real progress.
To address this, we introduce \emph{Atomic-Task Training}, which cuts each demonstration into short and verifiable atomic tasks (\cref{fig:atomic}).
Each atomic task starts from a state in the demonstration, so the agent can practice placing without grasping first.
This increases useful groups from 12\% to 40\%.

\begin{figure*}[t]
  \centering
  \includegraphics[width=\textwidth]{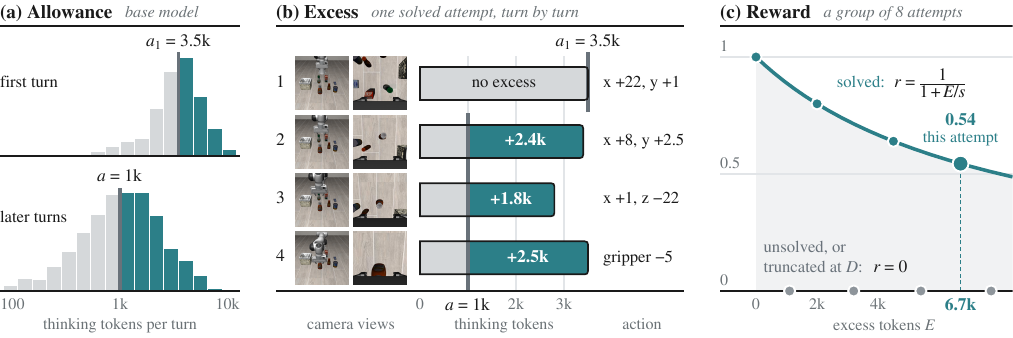}
  \caption{\textbf{Thinking Allowance Reward (TAR) discounts a success only for thinking beyond a per-turn allowance.}
  \textbf{(a)} The allowance is the median thinking length per turn in the base model's successful attempts.
  \textbf{(b)} Thinking within it is free, so a short extra turn costs nothing; only thinking beyond it (teal) adds to the excess $E$.
  \textbf{(c)} A success earns less as its excess grows, but always more than a failure (unsolved or truncated at $D$ tokens), which earns $0$.
  Frames and actions are real; the lengths in (b) and the group in (c) are illustrative.}
  \label{fig:tar}
\end{figure*}

The second limitation concerns the cost of each rollout.
Reasoning dominates token generation, but the binary reward treats brief and long reasoning the same and does not favor the concise one.
As a result, the average rollout grows from 12k to 43k tokens within 32 steps of atomic-task training.
To address this, we introduce the \emph{Thinking Allowance Reward} (TAR), which gives each turn a thinking allowance derived from the base model (\cref{fig:tar}).
A successful attempt is discounted only for thinking beyond this allowance.
Unlike length penalties on a whole response~\citep{arora2026training,aggarwal2025l1,yuan2026shorten}, TAR works per turn, so an extra turn to retry a missed grasp costs nothing.
TAR keeps rollouts short at a similar success rate.

Memory cost also grows at inference.
The agent keeps all its reasoning and images in context, so the context grows with every turn~\citep{lindenbauer2025complexity}.
On LIBERO, this history takes up over 90\% of PEAR's context, but much of it is no longer needed.
To address this, we introduce \emph{Action-aware Context Dropping} (ACD), which uses gripper actions as subtask boundaries~\citep{james2022q,shridhar2023perceiver}.
Once a subtask ends, ACD drops its reasoning and images but keeps the initial plan and every action and robot state (\cref{fig:acd}).
It needs no retraining and keeps success comparable.

\methodname{} combines Atomic-Task Training and TAR, and trains from atomic tasks to full tasks, with long-horizon tasks added last (\cref{fig:training}).
Training takes only 3k B200 GPU-hours against 33k H100 GPU-hours for PEAR.
Even so, \methodname{} improves the success rate on LIBERO~\citep{liu2023libero} from 73.4\% to 76.5\% and uses 78\% fewer tokens per episode.
It also outperforms PEAR on the perturbed benchmarks LIBERO-PRO~\citep{zhou2025libero} and LIBERO-Plus~\citep{fei2025libero}.
On the zero-shot RoboLab benchmark~\citep{yang2026robolab}, it improves the success rate from 20.4\% to 26.8\%.
At inference, it acts 6 to 11 times faster than PEAR on average, and ACD cuts the context per turn by over 40\%.

In summary, we propose \methodname{}, an efficient post-training method that trains stronger RUAs at a much lower cost.
The main idea is to improve rollout efficiency by addressing two limitations of the binary reward.
Atomic-Task Training and the Thinking Allowance Reward make training efficient, and Action-aware Context Dropping makes inference efficient.
Experiments on four benchmarks show that it is effective.
This work provides a strong and affordable baseline for future research on RL for RUAs.

%% file: sections/rethinking.tex
\vspace{-3pt}
\section{Rethinking RL Efficiency for RUAs}
\label{sec:rethinking}

We begin by studying where the computation goes when RL trains RUAs, using PEAR~\citep{tang2026training} as a case study.
PEAR trains with GRPO~\citep{shao2024deepseekmath}, sampling eight rollouts from the same initial state and assigning each a binary reward based on task success.
The total number of generated tokens can be expressed as
\begin{equation}
  N = S \cdot \frac{B}{\eta} \cdot \bar{L},
  \label{eq:tokens}
\end{equation}
where $S$ is the number of training steps, $B$ is the number of rollouts per update, $\eta$ is the fraction of generated rollouts used for updates, and $\bar{L}$ is the average rollout token length.
Rollout efficiency thus depends on $1/\eta$, how many rollouts are needed to obtain useful learning signals, and on $\bar{L}$, how much each rollout costs.
To measure both, we rerun the early stage of PEAR's training from the base model and record every rollout.

\vspace{-3pt}
\subsection{Most Rollouts Are Wasted}
\label{sec:signal}

\textbf{Low success rates waste most rollouts.}
GRPO relies on differences in rewards within each group.
When all eight rollouts succeed or all eight fail, the group provides no learning signal, and PEAR discards it~\citep{yu2026dapo}.
At the first training step, PEAR generates 8,536 rollouts to obtain 1,024 useful ones, discarding 88\% of the groups and spending 75\% of the step's time on them.
Even at step 10, 78\% of the groups are discarded.
For a rollout success probability $p$, a group of $n$ contains both successes and failures with probability $\eta(p) = 1 - p^n - (1-p)^n$.
With $n=8$, this drops from 57\% at $p=10\%$ to just 15\% at $p=2\%$, close to the base model's initial success rate.
Thus, RL wastes the most computation precisely when the model needs to learn the most.

\textbf{Binary rewards ignore partial progress.}
Manipulation tasks typically chain multiple subtasks, such as grasping and placing an object, but the binary reward counts only full-task completion.
At the first training step on LIBERO-Object, 18\% of rollouts lift an object, but only 13\% of those complete the task, resulting in a success rate of just 2.4\%.
In 73\% of the discarded groups of this suite, some rollouts lift an object while others do not, yet all receive zero reward.
Later subtasks are also rarely practiced, as 94\% of tokens are generated before any object is lifted.
Binary rewards thus cannot distinguish near-successful attempts from those making no progress, which is their first limitation.

\begin{figure*}[t]
  \centering
  \includegraphics[width=\textwidth]{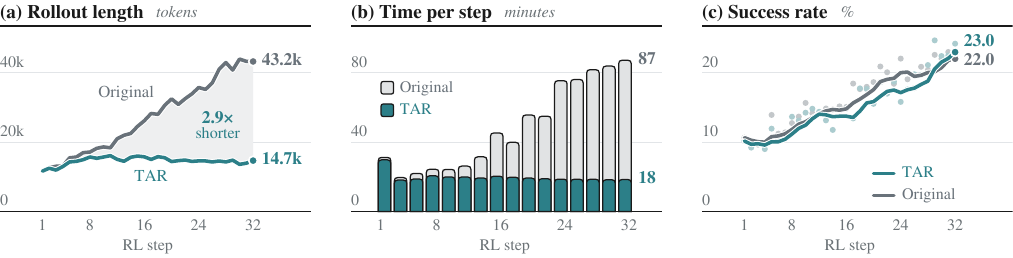}
  \caption{\textbf{TAR keeps rollouts short and training steps fast without compromising success rate.}
  The first 32 steps of atomic-task training, where the two runs differ only in the reward and the truncation length (32k tokens with TAR, 160k with the original binary reward).
  \textbf{(a)} Mean rollout length.
  \textbf{(b)} Wall time per step on 16 B200s, one bar per two steps.
  \textbf{(c)} Success rate per step (dots) and its 5-step average (lines), which reaches 23.0\% with TAR and 22.0\% with the original reward at step 32.}
  \label{fig:tar_curves}
\end{figure*}

\subsection{Every Rollout Is Expensive}
\label{sec:expensive}

\textbf{Reasoning dominates the cost of a rollout.}
At the first training step, each rollout generates 36k tokens on average, with 97\% spent on reasoning, which we call thinking tokens, and only 3\% on actual actions.

\textbf{Binary rewards do not favor concise reasoning.}
When several rollouts in a group succeed, the longest typically uses 1.6 times as many tokens as the shortest, yet both receive the same reward.
With no incentive to be concise, the average rollout grows from 12k to 43k tokens within 32 steps of atomic-task training.
Binary rewards thus cannot distinguish brief necessary reasoning from long redundant reasoning in successes, which is their second limitation.

\textbf{The two costs compound.}
With only 12\% of rollouts useful at the first training step and 36k tokens in each, PEAR generates 300k tokens per useful rollout.
Long reasoning also carries over to inference, where 13\% of PEAR's LIBERO episodes reach the 256k-token limit and consume 53\% of all tokens, but only one of them succeeds.
Efficient RL for RUAs must therefore address both limitations.

%% file: sections/method.tex
\section{Method}
\label{sec:method}

We introduce \methodname{} to address both limitations.
\emph{Atomic-Task Training} makes more rollouts useful, while the \emph{Thinking Allowance Reward} makes each rollout cheaper.
As shown in \cref{fig:training}, training follows a progressive curriculum from atomic tasks to full tasks, with long-horizon tasks added last, and this reward applies throughout.
At inference, \emph{Action-aware Context Dropping} further reduces the context that the policy processes.

\subsection{Atomic-Task Training}
\label{sec:atomic}

Full-task rollouts rarely succeed, and progress on individual subtasks receives no reward.
We therefore first train the policy on these subtasks, which we call \emph{atomic tasks}.

\textbf{Demonstrations provide start states, not actions.}
The base policy rarely completes the first subtask, so it cannot reliably reach the states where later ones begin.
Successful demonstrations provide valid states throughout the task.
We use them only to construct atomic tasks and never train the policy to reproduce their actions, so it learns entirely through RL.

\textbf{Each demonstration splits into several atomic tasks.}
We cut each demonstration into subtasks at its gripper actions.
Grasping ends when the gripper closes on the object, and placing ends when it opens and releases the object.
Other subtasks, such as opening a drawer, end when their goal condition is met.
Each subtask receives its own instruction, so ``put the soup in the basket'' becomes ``pick up the soup'' and ``place it in the basket''.
Intermediate states along the trajectory then become start states, as \cref{fig:atomic} shows.
Grasping starts at the beginning of the subtask or halfway through the reach, and placing starts when the object has just been grasped, has been lifted, or is halfway through the carry.
The simulator restores each state as the start of an independent rollout, so the policy can practice later subtasks without first completing the earlier ones.
Each rollout sees only the current state and the subtask instruction, lasts at most 10 turns, and is rewarded only for completing this subtask.
Training follows the same GRPO procedure as PEAR.
Together with LIBERO's own initial states, this gives 12,492 start states over 40 tasks, with almost as many for placing as for grasping.

\textbf{Atomic tasks improve rollout efficiency.}
At the first training step, 40\% of the rollouts are useful, compared with 12\% when the same base model trains on full tasks.
Atomic-task training also lays a solid foundation for full-task training, since the policy has already learned the individual subtasks and mainly needs to connect them.
As \cref{fig:training} shows, full-task success starts at 32.5\% instead of the base model's 2\%, and it climbs to 63.9\% within 15 steps.
Full-task training thus skips the costly early stage with almost no success.

\begin{figure*}[t]
  \centering
  \includegraphics[width=\textwidth]{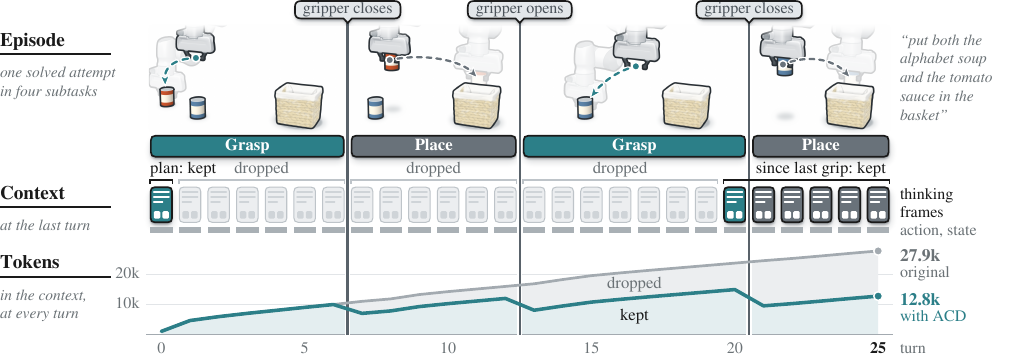}
  \caption{\textbf{Action-aware Context Dropping (ACD) uses gripper actions as boundaries for dropping context at inference.}
  \emph{Top:} each gripper action ends one subtask and starts the next.
  \emph{Middle:} thinking and camera frames before the last gripper action are dropped, except for the first turn, which holds the plan; actions and states always stay.
  \emph{Bottom:} the context thus shrinks at each gripper action instead of growing with the whole history.
  The episode is real; pictures are schematic, and original lengths are reconstructed.}
  \label{fig:acd}
\end{figure*}

\subsection{Thinking Allowance Reward}
\label{sec:tar}

Atomic tasks make more rollouts useful, but the reward still ignores the length of the reasoning, so each rollout keeps growing.
The \emph{Thinking Allowance Reward} (TAR) gives each turn an allowance, within which the policy can think freely, and penalizes only the excess.

\textbf{Each turn has a thinking allowance.}
Simply making the policy think less hurts performance.
At low reasoning effort, PEAR uses less than a third of its usual thinking tokens, and its success rate falls from 74.4\% to 21.9\%~\citep{tang2026training}.
Length penalties on the whole response~\citep{arora2026training,aggarwal2025l1,yuan2026shorten} are not ideal either, because they discourage useful extra turns, such as retrying a missed grasp.
We instead give each turn an allowance derived from the base model.
As \cref{fig:tar} shows, it is the median thinking length per turn in the base model's successful rollouts.
This gives $a_1 = 3.5$k tokens for the first turn, which plans the task, and $a = 1$k tokens for each later turn.
Both values stay fixed during training.

\textbf{Only excess thinking is penalized.}
Let $\ell_t$ be the number of thinking tokens at turn $t$ of a rollout with $T$ turns, and let $a_t$ be the allowance of this turn, with $a_t = a$ for all $t \geq 2$.
We discount the reward of a successful rollout by its total excess $E$ across all turns, which gives the reward $r$,
\begin{equation}
  E = \sum_{t=1}^{T} \max(0,\, \ell_t - a_t),
  \qquad
  r = \frac{1}{1 + E/s},
  \label{eq:tar}
\end{equation}
where $s$ sets the strength of the discount.
In the example of \cref{fig:tar}, an excess of 6.7k tokens lowers the reward from 1 to 0.54.
A failed rollout still receives 0, so every success earns more than any failure.
Extra turns cost nothing as long as each stays within its allowance.
The reward stays simple and verifiable, as it depends only on task success and token counts.
We also clip the advantages of successful rollouts at zero, so that a success is never discouraged.

\begin{table}[t]
  \centering
  \caption{\textbf{Most of the history can be dropped.}
  PEAR on 2,000 LIBERO episodes, keeping the thinking and frames of only some earlier turns.
  The gripper turn is the turn of the last gripper action.
  Recomputed tokens are those missing from the prefix cache.}
  \label{tab:context}
  \small
  \setlength{\tabcolsep}{2.6pt}
  \renewcommand{\arraystretch}{1.12}
  \begin{tabularx}{\columnwidth}{cXccc}
    \toprule
    \multicolumn{2}{l}{\textbf{Earlier turns kept}} & \textbf{Success} & \multicolumn{2}{c}{\textbf{Tokens per turn}} \\
    \cmidrule(r){1-2} \cmidrule(l){4-5}
    \textbf{First} & \textbf{Recent} & \textbf{(\%)} & \textbf{Context} & \textbf{Recomputed} \\
    \midrule
    -- & None & 38.1 & \phantom{0}2.9k & \phantom{0}1.1k \\
    \checkmark & None & 65.1 & \phantom{0}6.6k & \phantom{0}1.1k \\
    \checkmark & Last turn & 70.2 & 10.1k & \phantom{0}4.7k \\
    \checkmark & Last 4 turns & 72.4 & 19.5k & 13.7k \\
    \checkmark & ACD w/o gripper turn & 71.2 & 24.7k & \phantom{0}3.3k \\
    \rowcolor{oursrow}
    \checkmark & Action-aware (\textbf{ACD}) & 73.0 & 26.9k & \phantom{0}3.8k \\
    \checkmark & All & 73.4 & 44.9k & \phantom{0}3.9k \\
    \bottomrule
  \end{tabularx}
  \vspace{-11pt}
\end{table}

\textbf{TAR makes each rollout cheaper.}
\Cref{fig:tar_curves} compares TAR with the binary reward over the first 32 steps of atomic-task training.
At step 32, the average rollout has 14.7k tokens with TAR and 43.2k without it, at a similar success rate.
This suggests that TAR suppresses redundant reasoning without hurting RL training.
Shorter rollouts also allow a much smaller truncation length $D$ than PEAR's, which further reduces the waste on long-tail rollouts.
With both, the time per step stays at about 20 minutes from step 10 to step 32, while it rises from 24 to 87 minutes with the binary reward.
The shorter reasoning also carries over to inference, substantially reducing the average number of thinking tokens per episode.

\begin{table*}[t]
  \centering
  \caption{\textbf{\methodname{} reaches higher average success than PEAR on all three benchmarks, with over 80\% less training cost and 80\% less inference cost.}
  Training drops from 33k GPU-hours on 256 H100s to 3k GPU-hours on 16 B200s.
  Inference cost counts generated tokens, and teal marks the change from PEAR.
  All evaluations are run on B200s.
  LIBERO-Plus is averaged over variants.}
  \label{tab:main}
  \small
  \setlength{\tabcolsep}{6.8pt}
  \renewcommand{\arraystretch}{1.15}
  \begin{tabular}{llccccccc}
    \toprule
    & & \multicolumn{5}{c}{\textbf{Success (\%)} $\boldsymbol{\uparrow}$} & \textbf{Generated} $\boldsymbol{\downarrow}$ & \textbf{Context} $\boldsymbol{\downarrow}$ \\
    \cmidrule(lr){3-7} \cmidrule(lr){8-8} \cmidrule(l){9-9}
    \textbf{Benchmark} & \textbf{Model} & \textbf{Spatial} & \textbf{Object} & \textbf{Goal} & \textbf{Long} & \textbf{Average} & \textbf{tokens / episode} & \textbf{tokens / turn} \\
    \midrule
    \textbf{LIBERO} & Qwen3.8-27B (base) & \phantom{0}0.8 & \phantom{0}1.2 & \phantom{0}2.4 & \phantom{0}0.8 & \phantom{0}1.3 & 42.1k\novs{$-$00\%} & 37.7k\novs{$-$00\%} \\
    \baserule
    \benchsize{2,000 episodes} & PEAR & 85.6 & 97.2 & 57.4 & 53.4 & 73.4 & 58.8k\novs{$-$00\%} & 44.9k\novs{$-$00\%} \\
    \rowcolor{oursrow} \cellcolor{white} & \methodname{} (ours) & 80.0 & 98.2 & 75.8 & 52.0 & \textbf{76.5} & \textbf{13.0k}\vs{$-$78\%} & \textbf{18.5k}\vs{$-$59\%} \\
    \midrule
    \textbf{LIBERO-PRO} & Qwen3.8-27B (base) & \phantom{0}0.4 & \phantom{0}2.1 & \phantom{0}3.4 & \phantom{0}0.3 & \phantom{0}1.6 & 41.2k\novs{$-$00\%} & 36.3k\novs{$-$00\%} \\
    \baserule
    \benchsize{8,000 episodes} & PEAR & 77.5 & 82.7 & 46.9 & 40.1 & 61.8 & 72.0k\novs{$-$00\%} & 51.9k\novs{$-$00\%} \\
    \rowcolor{oursrow} \cellcolor{white} & \methodname{} (ours) & 72.7 & 83.0 & 57.3 & 40.2 & \textbf{63.3} & \textbf{14.4k}\vs{$-$80\%} & \textbf{19.9k}\vs{$-$62\%} \\
    \midrule
    \textbf{LIBERO-Plus} & Qwen3.8-27B (base) & \phantom{0}0.3 & \phantom{0}1.4 & \phantom{0}3.3 & \phantom{0}0.6 & \phantom{0}1.4 & 42.1k\novs{$-$00\%} & 37.5k\novs{$-$00\%} \\
    \baserule
    \benchsize{10,030 episodes} & PEAR & 76.7 & 81.0 & 45.6 & 40.8 & 60.7 & 77.6k\novs{$-$00\%} & 53.0k\novs{$-$00\%} \\
    \rowcolor{oursrow} \cellcolor{white} & \methodname{} (ours) & 71.3 & 83.4 & 61.5 & 43.4 & \textbf{64.8} & \textbf{14.2k}\vs{$-$82\%} & \textbf{19.7k}\vs{$-$63\%} \\
    \bottomrule
  \end{tabular}
\end{table*}

\subsection{Action-aware Context Dropping}
\label{sec:acd}

Even with shorter reasoning, the memory cost at inference still grows with every turn.
The history keeps the thinking and camera frames of all earlier turns, so the context and its KV cache grow linearly with the number of turns.
On LIBERO, this history takes up more than 90\% of PEAR's context.
\emph{Action-aware Context Dropping} (ACD) removes the part that the policy no longer needs.
It is used only at inference, and training always keeps the full history.

\textbf{Much of the history is redundant.}
We evaluate PEAR on 2,000 LIBERO episodes while removing the thinking and camera frames of earlier turns, and always keep all actions and robot states.
As shown in \cref{tab:context}, removing all of them reduces success from 73.4\% to 38.1\%.
Keeping the first turn restores success to 65.1\%, and adding the last four turns improves it to 72.4\%.
The remaining history accounts for over half of the context but adds only 1 point of success.

\textbf{Gripper actions mark subtask boundaries.}
Keeping a fixed number of recent turns is inefficient.
A one-turn window reduces success by 3.2 points, while a four-turn window recomputes 13.7k tokens per turn, because it keeps invalidating the prefix cache.
We instead use gripper actions as boundaries between subtasks~\citep{james2022q,shridhar2023perceiver}.
As shown in \cref{fig:acd}, ACD keeps the first turn, which holds the initial plan, and all turns since the last gripper action.
This includes the gripper turn itself, so the policy can check whether the action succeeded, and removing it reduces success from 73.0\% to 71.2\%.
Since the context only grows between gripper actions, ACD recomputes just 3.8k tokens per turn.

\textbf{ACD curbs context growth with comparable performance.}
On PEAR, ACD reduces the context from 44.9k to 26.9k tokens per turn, while success changes only from 73.4\% to 73.0\%.
It also applies to \methodname{} without retraining, with comparable performance.
Together, TAR reduces the tokens that the policy generates, while ACD reduces the context that it processes.

%% file: sections/experiments.tex
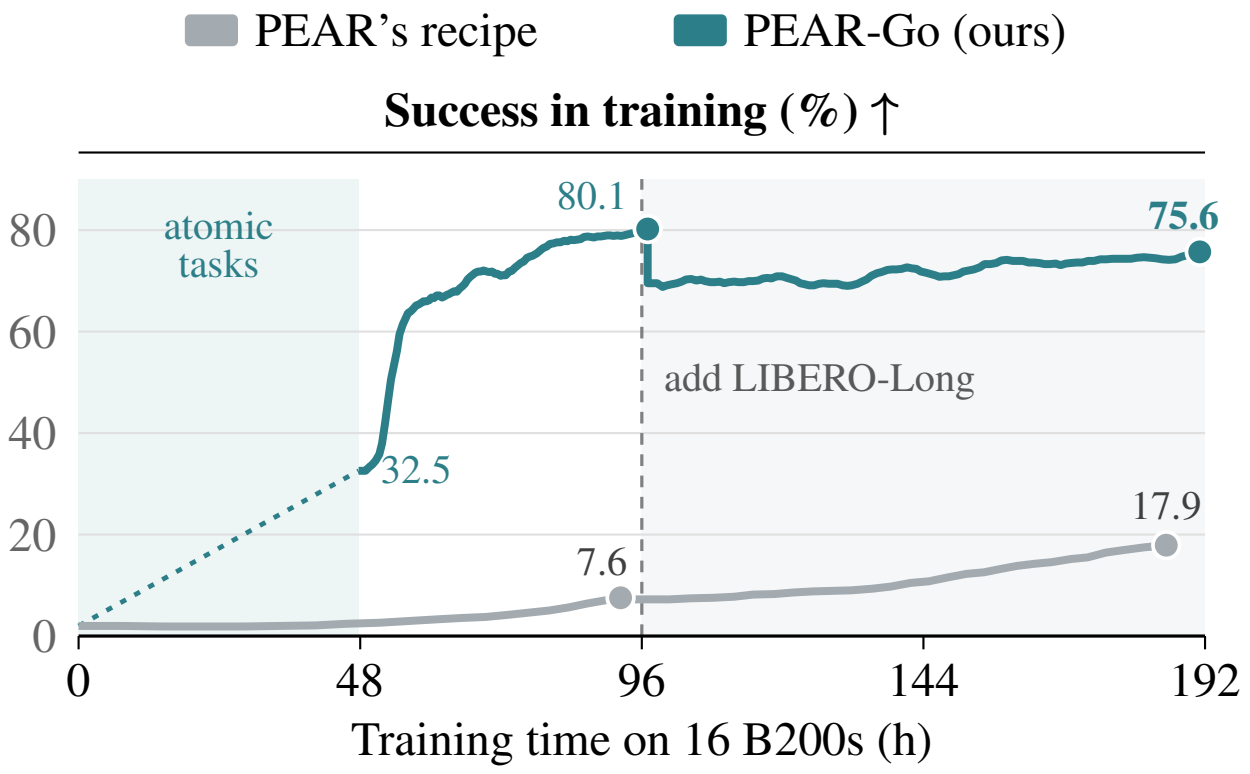
\begin{figure}[t]
  \centering
  \definecolor{eqpear}{HTML}{A3ABB1}
  \definecolor{eqlong}{HTML}{F6F7F8}
  \begin{tikzpicture}[x=1pt,y=1pt,every node/.style={inner sep=0pt}]
    \fill[eqlong] (106.0,0) rectangle (212.0,86.0);
    \fill[oursteal!8] (0,0) rectangle (52.7,86.0);
    \fill[eqpear,rounded corners=1pt] (20,111.0) rectangle (30,117.0); \node[anchor=base west,font=\small] at (33,111.0) {PEAR's recipe};
    \fill[oursteal,rounded corners=1pt] (112,111.0) rectangle (122,117.0); \node[anchor=base west,font=\small] at (125,111.0) {\methodname{} (ours)};
    \node[anchor=base,font=\small] at (106.0,96.0) {\textbf{Success in training (\%)} $\boldsymbol{\uparrow}$}; \draw[line width=0.4pt] (0,91.0) -- (212.0,91.0);
    \draw[black!12,line width=0.4pt] (0,19.1) -- (212.0,19.1);
    \draw[black!12,line width=0.4pt] (0,38.2) -- (212.0,38.2);
    \draw[black!12,line width=0.4pt] (0,57.3) -- (212.0,57.3);
    \draw[black!12,line width=0.4pt] (0,76.4) -- (212.0,76.4);
    \node[anchor=east,font=\footnotesize,text=black!60] at (-4,0.0) {0};
    \node[anchor=east,font=\footnotesize,text=black!60] at (-4,19.1) {20};
    \node[anchor=east,font=\footnotesize,text=black!60] at (-4,38.2) {40};
    \node[anchor=east,font=\footnotesize,text=black!60] at (-4,57.3) {60};
    \node[anchor=east,font=\footnotesize,text=black!60] at (-4,76.4) {80};
    \draw[oursteal,line width=0.9pt,dash pattern=on 1.2pt off 1.8pt] (0,1.9) -- (52.7,31.1);
    \node[anchor=north,font=\fontsize{7.6}{8}\selectfont,text=oursteal,align=center] at (26.4,80.0) {atomic\\[-1pt]tasks};
    \draw[black!50,line width=0.6pt,dash pattern=on 2.2pt off 1.8pt] (106.0,0) -- (106.0,86.0);
    \draw[eqpear,line width=1.5pt,line join=round] (0.0,1.9) -- (8.1,1.9) -- (16.0,1.8) -- (23.4,1.8) -- (31.1,1.8) -- (37.6,1.9) -- (44.6,2.0) -- (50.2,2.3) -- (56.6,2.5) -- (61.6,2.8) -- (66.7,3.1) -- (72.1,3.4) -- (76.7,3.6) -- (80.9,4.0) -- (84.7,4.4) -- (88.5,4.8) -- (92.3,5.4) -- (95.6,6.1) -- (99.0,6.7) -- (102.0,7.2) -- (102.0,6.9) -- (106.5,6.9) -- (111.1,6.9) -- (115.2,7.1) -- (119.4,7.2) -- (123.4,7.4) -- (126.9,7.8) -- (130.9,7.9) -- (134.6,8.2) -- (138.2,8.4) -- (141.7,8.5) -- (145.4,8.6) -- (149.3,8.9) -- (152.8,9.3) -- (156.6,10.0) -- (160.0,10.3) -- (163.4,11.0) -- (167.1,11.7) -- (170.4,12.0) -- (173.4,12.6) -- (176.6,13.2) -- (179.9,13.6) -- (183.1,13.9) -- (186.8,14.5) -- (189.9,14.8) -- (193.3,15.7) -- (196.8,16.2) -- (200.6,16.7) -- (204.7,17.1);
    \draw[oursteal,line width=1.5pt,line join=round] (52.7,31.1) -- (54.0,31.1) -- (54.7,31.8) -- (55.3,32.3) -- (55.9,33.0) -- (56.6,34.2) -- (57.1,36.2) -- (57.7,40.2) -- (58.3,44.7) -- (58.8,48.3) -- (59.9,53.6) -- (60.4,56.8) -- (61.0,58.6) -- (61.5,59.7) -- (62.0,60.8) -- (62.5,61.1) -- (63.0,61.6) -- (63.5,62.2) -- (64.0,62.4) -- (64.5,62.7) -- (64.9,63.0) -- (65.5,63.0) -- (66.0,63.2) -- (66.4,63.7) -- (66.9,63.6) -- (67.4,64.1) -- (67.9,64.1) -- (68.4,63.7) -- (68.8,63.9) -- (69.3,64.2) -- (69.8,64.4) -- (70.3,64.7) -- (70.7,64.9) -- (71.2,64.8) -- (71.7,65.4) -- (72.2,65.8) -- (72.7,66.3) -- (73.2,67.1) -- (73.7,67.6) -- (74.2,68.0) -- (74.7,68.4) -- (75.2,68.6) -- (75.7,68.6) -- (76.2,68.8) -- (76.8,68.6) -- (77.3,68.5) -- (77.8,68.6) -- (78.3,68.2) -- (78.8,68.2) -- (79.4,67.8) -- (79.9,67.9) -- (80.4,67.9) -- (81.0,68.6) -- (81.5,68.7) -- (82.1,69.3) -- (82.6,69.7) -- (83.2,70.2) -- (83.8,70.5) -- (84.4,71.2) -- (84.9,71.4) -- (85.5,71.6) -- (86.2,72.0) -- (86.8,72.5) -- (87.4,73.0) -- (88.1,73.3) -- (88.7,73.8) -- (89.4,73.9) -- (90.0,74.1) -- (90.7,74.1) -- (91.4,74.4) -- (92.0,74.3) -- (92.6,74.6) -- (93.2,74.5) -- (93.8,74.6) -- (94.5,74.7) -- (95.1,75.1) -- (95.8,75.2) -- (96.4,75.1) -- (97.0,75.0) -- (97.6,75.2) -- (98.3,75.2) -- (98.9,75.3) -- (99.5,75.4) -- (100.0,75.4) -- (100.7,75.3) -- (101.4,75.4) -- (102.1,75.3) -- (102.6,75.4) -- (103.4,75.6) -- (104.2,75.8) -- (104.8,75.9) -- (105.5,76.1) -- (106.3,76.4) -- (107.1,76.6) -- (107.1,66.4) -- (108.9,66.4) -- (109.9,65.7) -- (110.7,66.0) -- (111.6,66.2) -- (112.6,66.4) -- (113.5,66.7) -- (114.3,67.1) -- (115.3,67.2) -- (116.3,66.9) -- (117.1,67.1) -- (117.9,66.8) -- (118.9,66.6) -- (119.8,66.6) -- (120.7,66.7) -- (121.5,66.4) -- (122.4,66.6) -- (123.4,66.7) -- (124.2,66.6) -- (125.2,66.6) -- (126.1,66.8) -- (126.9,66.8) -- (127.9,66.9) -- (128.8,67.3) -- (129.6,67.4) -- (130.4,67.3) -- (131.4,67.7) -- (132.4,67.7) -- (133.3,67.4) -- (134.0,67.2) -- (135.0,66.9) -- (135.8,66.4) -- (136.7,66.2) -- (137.5,66.0) -- (138.4,66.0) -- (139.4,66.3) -- (140.2,66.4) -- (141.2,66.3) -- (142.0,66.3) -- (142.8,66.3) -- (143.8,66.0) -- (144.7,65.9) -- (145.5,66.0) -- (146.6,66.3) -- (147.4,66.7) -- (148.3,67.1) -- (149.2,67.8) -- (150.3,68.3) -- (151.1,68.5) -- (152.2,68.9) -- (153.1,69.0) -- (153.9,69.0) -- (154.9,69.1) -- (155.9,69.4) -- (156.8,69.2) -- (157.7,69.1) -- (158.5,68.6) -- (159.4,68.4) -- (161.2,67.9) -- (162.0,67.6) -- (162.9,67.7) -- (163.8,67.7) -- (164.7,67.9) -- (165.6,68.1) -- (166.5,68.6) -- (167.5,68.8) -- (168.5,69.0) -- (169.6,69.4) -- (170.5,70.0) -- (171.6,70.0) -- (172.7,70.2) -- (173.7,70.7) -- (174.7,70.8) -- (175.8,70.6) -- (176.8,70.6) -- (177.7,70.6) -- (178.8,70.3) -- (179.8,70.3) -- (180.8,70.2) -- (181.8,70.0) -- (182.8,70.0) -- (183.9,70.1) -- (184.8,69.8) -- (185.8,70.1) -- (186.7,70.2) -- (187.9,70.3) -- (188.9,70.3) -- (190.0,70.6) -- (191.1,70.6) -- (192.3,70.9) -- (193.4,70.9) -- (194.5,71.0) -- (195.6,71.0) -- (196.6,71.0) -- (198.0,71.0) -- (199.2,71.2) -- (200.5,71.3) -- (201.6,71.2) -- (202.7,71.1) -- (203.9,70.9) -- (205.2,70.8) -- (206.4,70.9) -- (207.6,71.4) -- (208.8,71.7) -- (209.9,72.1) -- (211.0,72.3);
    \filldraw[fill=oursteal,draw=white,line width=0.7pt] (211.0,72.3) circle (2.5);
    \filldraw[fill=eqpear,draw=white,line width=0.7pt] (204.7,17.1) circle (2.5);
    \filldraw[fill=oursteal,draw=white,line width=0.7pt] (107.1,76.6) circle (2.5);
    \filldraw[fill=eqpear,draw=white,line width=0.7pt] (102.0,7.2) circle (2.5);
    \node[anchor=south east,font=\fontsize{7.6}{8}\selectfont,text=oursteal] at (103.5,80.1) {80.1};
    \node[anchor=south east,font=\fontsize{7.6}{8}\selectfont,text=black!75] at (103.5,11.2) {7.6};
    \node[anchor=south,font=\fontsize{7.6}{8}\selectfont,text=oursteal] at (208.0,76.3) {\textbf{75.6}};
    \node[anchor=south,font=\fontsize{7.6}{8}\selectfont,text=black!75] at (204.7,21.6) {17.9};
    \node[anchor=north west,font=\fontsize{7.6}{8}\selectfont,text=oursteal] at (56.7,34.1) {32.5};
    \node[anchor=west,font=\fontsize{7.6}{8}\selectfont,text=black!65] at (110.0,47.8) {add LIBERO-Long};
    \draw[line width=0.6pt] (0,0) -- (212.0,0);
    \draw[line width=0.4pt] (0.0,0) -- (0.0,-2.5); \node[anchor=north,font=\footnotesize] at (0.0,-5) {0};
    \draw[line width=0.4pt] (53.0,0) -- (53.0,-2.5); \node[anchor=north,font=\footnotesize] at (53.0,-5) {48};
    \draw[line width=0.4pt] (106.0,0) -- (106.0,-2.5); \node[anchor=north,font=\footnotesize] at (106.0,-5) {96};
    \draw[line width=0.4pt] (159.0,0) -- (159.0,-2.5); \node[anchor=north,font=\footnotesize] at (159.0,-5) {144};
    \draw[line width=0.4pt] (212.0,0) -- (212.0,-2.5); \node[anchor=north,font=\footnotesize] at (212.0,-5) {192};
    \node[anchor=north,font=\small] at (106.0,-16) {Training time on 16 B200s (h)};
  \end{tikzpicture}
  \caption{\textbf{With the same compute, PEAR's recipe stays far below \methodname{}.}
  Both start from the base model, and \methodname{} first trains on atomic tasks (dotted).
  Success is a 5-step average over the training rollouts on full tasks, with equal weight per task.}
  \label{fig:equal-compute}
\end{figure}

\section{Experiments}
\label{sec:experiments}

\subsection{Experimental Setup}

\textbf{Models.}
We compare three models with the same architecture.
Qwen3.8-27B is the base model.
PEAR~\citep{tang2026training} trains it on full LIBERO tasks with a binary reward, and we use the released checkpoint that is trained only on LIBERO.
\methodname{} starts from the same base model, and we report the checkpoint of the last training stage in \cref{fig:training} with the highest success rate on training rollouts.

\begin{figure*}[t]
  \centering
  \definecolor{rlbase}{HTML}{DCE0E3}
  \definecolor{rlpear}{HTML}{A3ABB1}
  \newcommand{\rlbar}[4]{%
    \ifdim#2pt>1pt %
      \filldraw[draw=black,line width=0.8pt,fill=#3] (#1,0) {[rounded corners=1.4pt] -- (#1,#2) -- (#1+13.5,#2)} -- (#1+13.5,0) -- cycle;
    \fi
    \node[anchor=south, inner sep=0.5pt, fill=white, font=\fontsize{7.6}{8}\selectfont] at (#1+6.75,#2+1.7) {#4};}
  \newcommand{\rlgroup}[9]{%
    \rlbar{#1}{#4}{rlbase}{\textcolor{black!55}{#5}}%
    \rlbar{#1+16}{#6}{rlpear}{\textcolor{black!75}{#7}}%
    \rlbar{#1+32}{#8}{oursteal}{\textcolor{oursteal}{\textbf{#9}}}%
    \node[anchor=north, inner sep=0pt, font=\small] at (#1+22.75,-4.5) {#2\strut};
    \node[anchor=north, inner sep=0pt, font=\footnotesize, text=black!50] at (#1+22.75,-14.5) {#3\strut};}
  \newcommand{\rlpanel}[5]{%
    \foreach \y/\n in {27.7/#4,55.4/#5}{\draw[black!12,line width=0.4pt] (#1,\y) -- (#2,\y);
      \node[anchor=east, inner sep=0pt, font=\fontsize{6.6}{7}\selectfont, text=black!50] at (#1-1.5,\y) {\n};}
    \node[anchor=base, inner sep=0pt, font=\small] at ({(#1+#2)/2},83) {\textbf{#3}};
    \draw[line width=0.4pt] (#1,78.5) -- (#2,78.5);
    }
  \begin{tikzpicture}[x=1pt,y=1pt]
    \foreach \x/\c/\n in {118/rlbase/Qwen3.8-27B (base),228/rlpear/PEAR,286/oursteal/\methodname{} (ours)}{
      \filldraw[draw=black,line width=0.8pt,fill=\c, rounded corners=1pt] (\x,99) rectangle (\x+10,105);
      \node[anchor=base west, inner sep=0pt, font=\small] at (\x+13.5,99) {\n};}
    \rlpanel{9}{64.5}{Success (\%) $\boldsymbol{\uparrow}$}{15}{30}
    \rlgroup{14}{Overall}{120 tasks}{8.9}{4.8}{37.7}{20.4}{49.6}{26.8}
    \rlpanel{74}{239.5}{By difficulty}{15}{30}
    \rlgroup{79}{Simple}{64}{8.0}{4.3}{42.6}{23.0}{59.6}{32.2}
    \rlgroup{134}{Moderate}{39}{14.2}{7.7}{41.8}{22.6}{47.0}{25.4}
    \rlgroup{189}{Complex}{17}{0.4}{0.0}{10.9}{5.9}{18.5}{10.0}
    \rlpanel{249}{414.5}{By skill}{15}{30}
    \rlgroup{254}{Visual}{84}{6.7}{3.6}{27.8}{15.0}{47.5}{25.7}
    \rlgroup{309}{Relational}{42}{8.9}{4.8}{48.8}{26.4}{44.4}{24.0}
    \rlgroup{364}{Procedural}{34}{6.8}{3.7}{22.4}{12.1}{33.1}{17.9}
    \rlpanel{431.5}{487}{Tokens $\boldsymbol{\downarrow}$}{90k}{180k}
    \rlgroup{436.5}{Generated}{per episode}{25.0}{82k}{60}{196k}{11.8}{39k}
    \foreach \l/\r in {9/64.5,74/239.5,249/414.5,431.5/487}{\draw[line width=0.8pt] (\l,0) -- (\r,0);}
  \end{tikzpicture}
  \caption{\textbf{\methodname{} generalizes zero-shot to RoboLab-120 better than PEAR, with 80\% fewer generated tokens.}
  Both are trained only on LIBERO.
  Success is over 1,200 episodes, and a task can need more than one skill.}
  \label{fig:robolab}
\end{figure*}
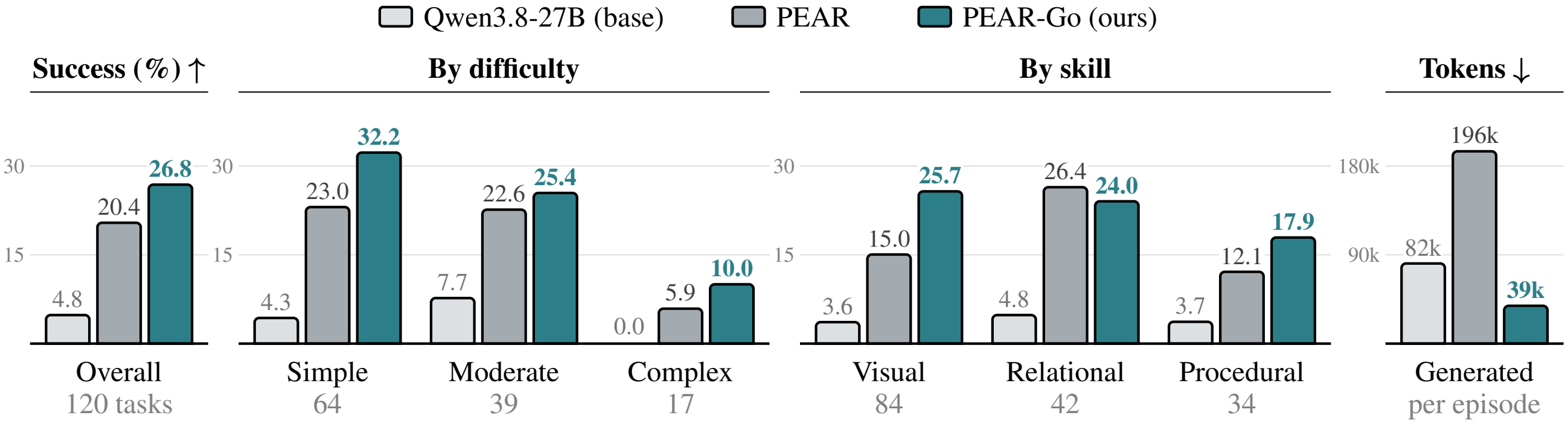

\textbf{Benchmarks.}
LIBERO~\citep{liu2023libero} has 40 manipulation tasks in four suites, and we run 50 episodes per task.
It is the only benchmark used for training.
We also test on three benchmarks that neither model has seen.
LIBERO-PRO~\citep{zhou2025libero} changes the goal, the instruction, the object appearance, or the object positions of the LIBERO tasks.
LIBERO-Plus~\citep{fei2025libero} covers seven types of perturbation, such as the camera view, the lighting, and the initial pose of the robot.
RoboLab-120~\citep{yang2026robolab} has 120 tasks with new objects and scenes in a different simulator.

\textbf{Settings and metrics.}
All three models are evaluated in the same way, with a sampling temperature of 1, a top-$p$ of 0.95, and at most 256k tokens per episode.
Besides the success rate, we report the generated tokens per episode, the context tokens per turn, and the average latency per action.
We compute the latency from the generated tokens at 11.3\,ms per token, the speed we measure for a single request on one B200.
It does not include prompt processing or robot motion.
All results use the full history unless we state that ACD is applied.

\subsection{Results on LIBERO Benchmarks}

\textbf{\methodname{} demonstrates superior performance at a much lower training and inference cost.}
Its training takes 3k GPU-hours on 16 B200s, compared with 33k GPU-hours on 256 H100s for PEAR.
Even so, \cref{tab:main} shows that it achieves higher success on all three benchmarks, reaching 76.5\% on LIBERO against 73.4\% for PEAR.
It also generates about 80\% fewer tokens per episode on average.

\textbf{\methodname{} maintains its advantage on unseen perturbed tasks.}
It leads by 1.5 points on LIBERO-PRO and by 4.1 points on LIBERO-Plus.
\Cref{tab:perturb} in the appendix gives the results for each type of perturbation.
On LIBERO-Plus, it is ahead for all seven types of perturbation, from 1.1 points for a new object layout to 7.0 points for a new starting pose of the robot.
On LIBERO-PRO, its lead comes from episodes where the task itself changes, while the two models are nearly equal under the other perturbations.
Across the suites, however, \methodname{} is 10 to 18 points better on Goal, while PEAR is about 5 points better on Spatial.

\textbf{\methodname{} far outperforms PEAR at the same training cost.}
PEAR was trained on different hardware, so we also run its recipe from the base model on our 16 B200s, for about the same time as \methodname{}.
To fit in our GPU memory, its second stage uses a truncation length of 160k instead of 256k.
As \cref{fig:equal-compute} shows, the success rate of its training rollouts climbs only to 17.9\%, compared with 75.6\% for \methodname{}.
PEAR's recipe spends its early computation on full tasks that the policy can rarely solve, whereas atomic tasks give \methodname{} useful rollouts from the start.
PEAR's recipe is still improving at this point, so it can learn but needs more compute.
On the 2,000 evaluation episodes of LIBERO, it reaches 18.0\%, compared with 76.5\% for \methodname{} at the same training cost.

\subsection{Zero-Shot Transfer to RoboLab}

\textbf{\methodname{} transfers better with less thinking.}
RoboLab-120 tests whether the skills learned on LIBERO carry over to new objects and scenes.
As \cref{fig:robolab} shows, \methodname{} succeeds in 26.8\% of its episodes, compared with 20.4\% for PEAR and 4.8\% for the base model.
The gain is clearest on simple tasks and on tasks that need visual skills, while the two models are close on relational tasks.
\methodname{} also generates 80\% fewer tokens.
PEAR often keeps thinking until it runs out of tokens, and about 75\% of its episodes end at the 256k-token limit.
This happens in only 2\% of the episodes with \methodname{}, whose failures mostly reach the time limit of the benchmark instead.

\subsection{Inference Efficiency}

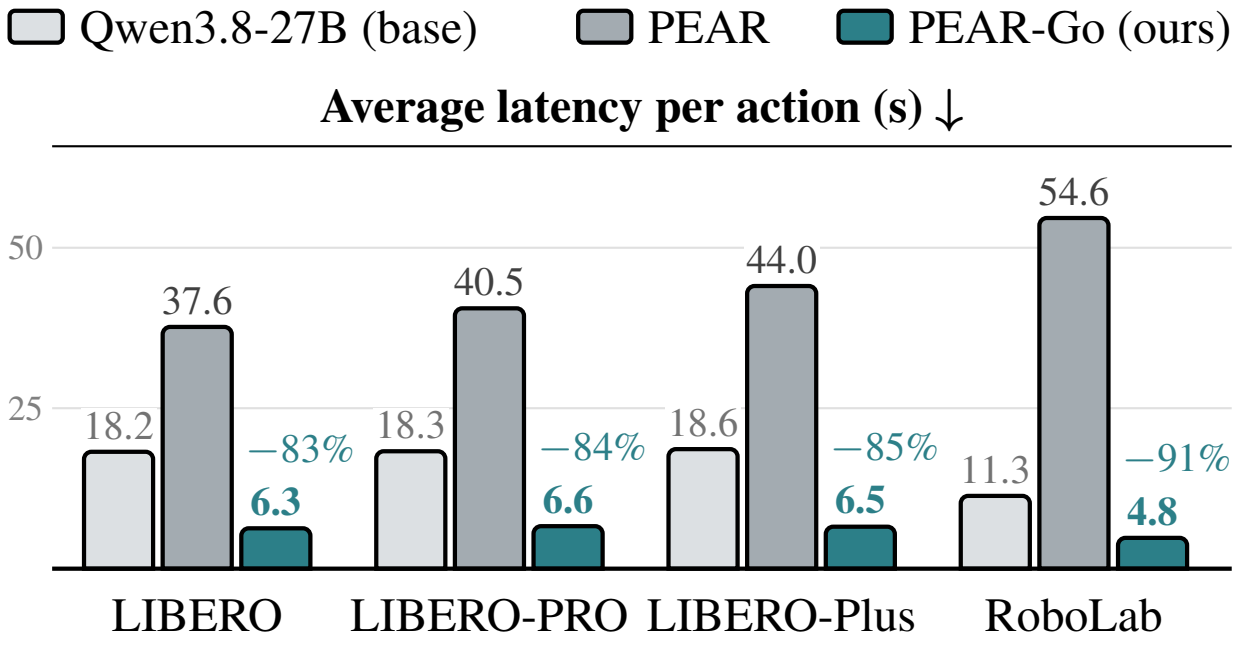
\begin{figure}[t]
  \centering
  \definecolor{rlbase}{HTML}{DCE0E3}
  \definecolor{rlpear}{HTML}{A3ABB1}
  \begin{tikzpicture}[x=1pt,y=1pt,every node/.style={inner sep=0pt}]
    \filldraw[draw=black,line width=0.8pt,fill=rlbase,rounded corners=1pt] (2,99.0) rectangle (12,105.0); \node[anchor=base west,font=\small] at (15,99.0) {Qwen3.8-27B (base)};
    \filldraw[draw=black,line width=0.8pt,fill=rlpear,rounded corners=1pt] (109,99.0) rectangle (119,105.0); \node[anchor=base west,font=\small] at (122,99.0) {PEAR};
    \filldraw[draw=black,line width=0.8pt,fill=oursteal,rounded corners=1pt] (158,99.0) rectangle (168,105.0); \node[anchor=base west,font=\small] at (171,99.0) {\methodname{} (ours)};
    \node[anchor=base,font=\small] at (121.0,84.0) {\textbf{Average latency per action (s)} $\boldsymbol{\downarrow}$}; \draw[line width=0.4pt] (10.0,79.5) -- (232.0,79.5);
    \draw[black!12,line width=0.4pt] (10.0,30.2) -- (232.0,30.2); \node[anchor=east,font=\fontsize{6.6}{7}\selectfont,text=black!50] at (8.5,30.2) {25};
    \draw[black!12,line width=0.4pt] (10.0,60.4) -- (232.0,60.4); \node[anchor=east,font=\fontsize{6.6}{7}\selectfont,text=black!50] at (8.5,60.4) {50};
    \filldraw[draw=black,line width=0.8pt,fill=rlbase] (16.0,0) {[rounded corners=1.4pt] -- (16.0,22.0) -- (29.0,22.0)} -- (29.0,0) -- cycle; \node[anchor=south,inner sep=0.5pt,fill=white,font=\fontsize{7.6}{8}\selectfont,text=black!55] at (22.5,23.7) {18.2};
    \filldraw[draw=black,line width=0.8pt,fill=rlpear] (30.8,0) {[rounded corners=1.4pt] -- (30.8,45.5) -- (43.8,45.5)} -- (43.8,0) -- cycle; \node[anchor=south,inner sep=0.5pt,fill=white,font=\fontsize{7.6}{8}\selectfont,text=black!75] at (37.3,47.2) {37.6};
    \filldraw[draw=black,line width=0.8pt,fill=oursteal] (45.6,0) {[rounded corners=1.4pt] -- (45.6,7.6) -- (58.6,7.6)} -- (58.6,0) -- cycle; \node[anchor=south,inner sep=0.5pt,fill=white,font=\fontsize{7.6}{8}\selectfont,text=oursteal] at (52.1,9.3) {\textbf{6.3}};
    \node[anchor=south west,font=\fontsize{7.6}{8}\selectfont,text=oursteal] at (46.2,19.1) {$-$83\%};
    \node[anchor=north,font=\small] at (37.3,-4.5) {LIBERO\strut};
    \filldraw[draw=black,line width=0.8pt,fill=rlbase] (71.0,0) {[rounded corners=1.4pt] -- (71.0,22.1) -- (84.0,22.1)} -- (84.0,0) -- cycle; \node[anchor=south,inner sep=0.5pt,fill=white,font=\fontsize{7.6}{8}\selectfont,text=black!55] at (77.5,23.8) {18.3};
    \filldraw[draw=black,line width=0.8pt,fill=rlpear] (85.8,0) {[rounded corners=1.4pt] -- (85.8,49.0) -- (98.8,49.0)} -- (98.8,0) -- cycle; \node[anchor=south,inner sep=0.5pt,fill=white,font=\fontsize{7.6}{8}\selectfont,text=black!75] at (92.3,50.7) {40.5};
    \filldraw[draw=black,line width=0.8pt,fill=oursteal] (100.6,0) {[rounded corners=1.4pt] -- (100.6,8.0) -- (113.6,8.0)} -- (113.6,0) -- cycle; \node[anchor=south,inner sep=0.5pt,fill=white,font=\fontsize{7.6}{8}\selectfont,text=oursteal] at (107.1,9.7) {\textbf{6.6}};
    \node[anchor=south west,font=\fontsize{7.6}{8}\selectfont,text=oursteal] at (101.2,19.5) {$-$84\%};
    \node[anchor=north,font=\small] at (92.3,-4.5) {LIBERO-PRO\strut};
    \filldraw[draw=black,line width=0.8pt,fill=rlbase] (126.0,0) {[rounded corners=1.4pt] -- (126.0,22.5) -- (139.0,22.5)} -- (139.0,0) -- cycle; \node[anchor=south,inner sep=0.5pt,fill=white,font=\fontsize{7.6}{8}\selectfont,text=black!55] at (132.5,24.2) {18.6};
    \filldraw[draw=black,line width=0.8pt,fill=rlpear] (140.8,0) {[rounded corners=1.4pt] -- (140.8,53.2) -- (153.8,53.2)} -- (153.8,0) -- cycle; \node[anchor=south,inner sep=0.5pt,fill=white,font=\fontsize{7.6}{8}\selectfont,text=black!75] at (147.3,54.9) {44.0};
    \filldraw[draw=black,line width=0.8pt,fill=oursteal] (155.6,0) {[rounded corners=1.4pt] -- (155.6,7.9) -- (168.6,7.9)} -- (168.6,0) -- cycle; \node[anchor=south,inner sep=0.5pt,fill=white,font=\fontsize{7.6}{8}\selectfont,text=oursteal] at (162.1,9.6) {\textbf{6.5}};
    \node[anchor=south west,font=\fontsize{7.6}{8}\selectfont,text=oursteal] at (156.2,19.4) {$-$85\%};
    \node[anchor=north,font=\small] at (147.3,-4.5) {LIBERO-Plus\strut};
    \filldraw[draw=black,line width=0.8pt,fill=rlbase] (181.0,0) {[rounded corners=1.4pt] -- (181.0,13.7) -- (194.0,13.7)} -- (194.0,0) -- cycle; \node[anchor=south,inner sep=0.5pt,fill=white,font=\fontsize{7.6}{8}\selectfont,text=black!55] at (187.5,15.4) {11.3};
    \filldraw[draw=black,line width=0.8pt,fill=rlpear] (195.8,0) {[rounded corners=1.4pt] -- (195.8,66.0) -- (208.8,66.0)} -- (208.8,0) -- cycle; \node[anchor=south,inner sep=0.5pt,fill=white,font=\fontsize{7.6}{8}\selectfont,text=black!75] at (202.3,67.7) {54.6};
    \filldraw[draw=black,line width=0.8pt,fill=oursteal] (210.6,0) {[rounded corners=1.4pt] -- (210.6,5.8) -- (223.6,5.8)} -- (223.6,0) -- cycle; \node[anchor=south,inner sep=0.5pt,fill=white,font=\fontsize{7.6}{8}\selectfont,text=oursteal] at (217.1,7.5) {\textbf{4.8}};
    \node[anchor=south west,font=\fontsize{7.6}{8}\selectfont,text=oursteal] at (211.2,17.3) {$-$91\%};
    \node[anchor=north,font=\small] at (202.3,-4.5) {RoboLab\strut};
    \draw[line width=0.8pt] (10.0,0) -- (232.0,0);
  \end{tikzpicture}
  \caption{\textbf{\methodname{} acts 6--11$\times$ faster than PEAR on average.}
  Latency is averaged over all actions, at 11.3\,ms per generated token on one B200, and teal marks the change from PEAR.}
  \label{fig:latency}
\end{figure}

\textbf{\methodname{} acts 6--11$\times$ faster.}
The robot waits while the policy thinks, so long thinking delays every action.
As \cref{fig:latency} shows, the average latency on LIBERO rises from 18.2\,s with the base model to 37.6\,s with PEAR, while \methodname{} reduces it to 6.3\,s.
The gap is even larger on RoboLab, with 4.8\,s compared with 54.6\,s.
On successful episodes alone, \methodname{} is still about twice as fast on LIBERO and almost six times as fast on RoboLab.

\begin{table}[t]
  \centering
  \caption{\textbf{ACD cuts the context per turn by 40--69\% while maintaining comparable success.}
  Success is in \%, without retraining.}
  \label{tab:acd-results}
  \small
  \setlength{\tabcolsep}{3.15pt}
  \renewcommand{\arraystretch}{1.2}
  \setlength{\aboverulesep}{0pt}
  \setlength{\belowrulesep}{0pt}
  \newcommand{\up}{\rule{0pt}{2.75ex}}
  \newcommand{\dn}{\rule[-1.15ex]{0pt}{0pt}}
  \begin{tabular}{@{}llc>{\columncolor{oursrow}}cc>{\columncolor{oursrow}}c}
    \toprule
    & & \multicolumn{2}{c}{\up\dn\textbf{Context} $\boldsymbol{\downarrow}$} & \multicolumn{2}{c}{\textbf{Success} $\boldsymbol{\uparrow}$} \\
    \cmidrule(r){3-4} \cmidrule{5-6}
    \up\dn\textbf{Benchmark} & \textbf{Model} & \textbf{Full} & \textbf{ACD} & \textbf{Full} & \textbf{ACD} \\
    \midrule
    \up\textbf{LIBERO} & PEAR & 44.9k & 26.9k\vs{$-$40\%} & 73.4 & 73.0 \\
    \dn & \methodname{} & 18.5k & 10.8k\vs{$-$42\%} & 76.5 & 76.2 \\
    \midrule
    \up\textbf{LIBERO-PRO} & PEAR & 51.9k & 28.4k\vs{$-$45\%} & 61.8 & 60.3 \\
    \dn & \methodname{} & 19.9k & 11.3k\vs{$-$43\%} & 63.3 & 60.9 \\
    \midrule
    \up\textbf{LIBERO-Plus} & PEAR & 53.0k & 29.0k\vs{$-$45\%} & 60.7 & 60.3 \\
    \dn & \methodname{} & 19.7k & 11.2k\vs{$-$43\%} & 64.8 & 64.1 \\
    \midrule
    \up\textbf{RoboLab} & PEAR & 106.0k & 36.8k\vs{$-$65\%} & 20.4 & 21.8 \\
    \dn & \methodname{} & 72.1k & 22.3k\vs{$-$69\%} & 26.8 & 24.9 \\
    \bottomrule
  \end{tabular}
\end{table}

\textbf{ACD substantially reduces the context while maintaining comparable success.}
We also apply ACD to both models without retraining.
As \cref{tab:acd-results} shows, it cuts the context per turn by 40--45\% on the LIBERO benchmarks and by 65--69\% on RoboLab, where episodes are longer and more history accumulates.
Success remains comparable, and that of PEAR on RoboLab even rises slightly, which suggests that much of the dropped history is redundant.
For \methodname{}, generated tokens rise by only 1--4\% on the three LIBERO benchmarks.
They rise by 31\% on RoboLab, but remain 74\% below those of PEAR.
With ACD, \methodname{} reads 76--79\% fewer tokens per turn than PEAR alone on all four benchmarks, which saves memory at inference. 

\suppressfloats[t]

%% file: sections/related_work.tex
\section{Related Work}
\label{sec:related_work}

\textbf{Robot-use agents.}
Unlike vision-language-action models~\citep{kim2024openvla,black2024pi_0,intelligence2025pi_,brohan2023rt,team2025gemini,bjorck2025gr00t} and world action models~\citep{wu2024unleashing,hu2024video,zhu2025unified,cen2025worldvla,kim2026cosmos,ye2026world,li2026causal}, which learn dedicated action policies from action-labeled robot data, 
robot-use agents retain general-purpose reasoning models that observe the scene, reason in language, and issue textual control decisions in a closed loop~\citep{yao2022react,huang2022inner}.
Early systems used language models to select skills, write control programs, or compose value maps, delegating low-level control~\citep{ahn2022can,liang2023code,huang2023voxposer}.
With advances in multimodal reasoning, frozen frontier models can themselves serve as manipulation policies~\citep{zhang2026unexpected,yang2026astranomy,team2026systematically,du2026agentrobocritic}.
Recent harness-based agents~\citep{chen2026show,lai2026toward,wu2026embo} let such models write their own control programs~\citep{chu2026openrua,si2026fewer}, call a frozen VLA as a retryable primitive~\citep{zhang2026harness}, build reusable skill libraries~\citep{lu2026aspire}, or adapt via in-context learning~\citep{cheng2026context}.
Open-weight models are also post-trained in such harnesses to improve robot-use capabilities~\citep{fu2026cap}.
Some methods use SFT on trajectories distilled from stronger, often proprietary, models before RL~\citep{fan2026captain,liu2026agenticroborl,dai2026embodyagent,li2026roboharness,guo2026fast,liu2026guava}, while others train without external teachers, using task-success rewards or their own successful rollouts~\citep{si2026fewer,pikus2026pretraining}.
PEAR instead dispenses with the agent harness: the model directly outputs end-effector motion commands from camera images and robot state, and is trained through RL with a binary task-success reward and no demonstrations~\citep{tang2026training}.
\methodname{} keeps this harness-free setting and improves both training and inference efficiency.

\textbf{Efficient reinforcement learning.}
RL with verifiable rewards often trains reasoning models via group-relative policy optimization~\citep{shao2024deepseekmath,guo2025deepseek,team2025kimi,yu2026dapo}.
Rollout groups with identical rewards yield zero group-relative advantages~\citep{yu2026dapo}, so training efficiency depends on the availability and generation cost of informative rollouts.
Prior work improves learning signals by selecting suitably difficult problems~\citep{chen2025self,qu2026can,li2026adacurl,zhou2026easy}, relabeling trajectories with achieved goals~\citep{andrychowicz2017hindsight,xu2026learning}, or adding dense intermediate rewards~\citep{lu2026vla,wang2026information}.
Other work changes episode start states~\citep{florensa2017reverse,uchendu2023jump,yin2026emergent}, including resets to intermediate demonstration states~\citep{nair2018overcoming,tao2024reverse,bauza2025demostart}.
These methods typically retain the full-task objective, whereas each of our atomic tasks defines a short-horizon problem with its own instruction and verifiable success condition.
All atomic tasks are available for sampling from the outset, demonstrations are used for state initialization rather than action supervision, and no dense progress reward is introduced.
To reduce rollout costs, prior work favors shorter correct responses~\citep{arora2026training,luo2026o1,yuan2026shorten}, imposes token budgets~\citep{aggarwal2025l1,hou2025thinkprune}, adapts penalties to difficulty or target length~\citep{xiang2025just,li2026leash}, or teaches models when to skip thinking~\citep{zhang2025adaptthink}.
These methods primarily target single-turn problems, whereas in robot-use episodes greater total reasoning length may reflect necessary environment interactions rather than redundant reasoning.
TAR therefore uses a turn-aware thinking allowance calibrated from the base model's successful rollouts.
Reasoning within the allowance and additional interaction turns incur no penalty, and every success receives a higher reward than any failure, regardless of reasoning length.

%% file: sections/limitations.tex
\section{Limitations and Future Work}
\label{sec:limitations}

First, \methodname{} still relies on the base model for a cold start.
Atomic tasks make far more rollouts useful, but if the base model never succeeds even on them, RL receives no signal and cannot begin.
We plan to study how to build robot-use capabilities into vision-language models efficiently during pretraining.
Second, \methodname{} greatly reduces reasoning tokens at inference but does not yet reach real-time control.
It is orthogonal to and compatible with inference acceleration such as speculative decoding, quantization, and kernel optimization.
We plan to combine them toward real-time control and greater practical value.

%% file: sections/conclusion.tex
\section{Conclusion}
\label{sec:conclusion}

In this paper, we present \methodname{}, an efficient post-training method for robot-use agents.
Two limitations of the binary reward lead to low rollout efficiency, and thus to prohibitive training costs.
\methodname{} addresses both limitations while keeping the reward simple and verifiable.
Atomic-Task Training makes more rollouts useful, and the Thinking Allowance Reward keeps each rollout short.
At inference, Action-aware Context Dropping removes the reasoning and images of finished subtasks without retraining.
On LIBERO, \methodname{} improves the success rate over PEAR while reducing training costs by over 80\% and inference token costs by 78\%.
This advantage extends to the perturbed LIBERO benchmarks and to zero-shot transfer on RoboLab.
We hope that this work makes RL for robot-use agents more affordable and more efficient to scale, and brings these agents closer to practical use.

%% file: sections/impact.tex
\section*{Impact Statement}

This work aims to make reinforcement learning for robot-use agents more efficient.
By improving rollout efficiency, \methodname{} reduces training costs by over 80\%, which makes it more practical to scale up RL for these agents.
It also reduces inference token costs by about 80\%, so the robot waits far less for each action, which brings these agents closer to practical use.

%% file: sections/appendix.tex
This appendix gives the details of training, evaluation, and the method, followed by more results.

\section{Training Details}
\label{app:details}

\subsection{Observations, Actions, and Prompt}
\label{app:interface}

\textbf{One turn.}
We use PEAR's interface and prompt without changes~\citep{tang2026training}.
At each turn, the policy receives the robot state as text and two images of $512 \times 512$ pixels, one from a fixed camera and one from a camera on the wrist.
Each image takes 256 tokens.
The state gives the position of the gripper in centimeters, its roll, pitch, and yaw in radians, and its width in centimeters.
The policy thinks and then ends its response with a JSON block that contains the change of each of these seven values.

\textbf{Carrying out an action.}
A controller moves the arm in a closed loop until it rests at the target or is blocked, for at most 100 control steps.
For the gripper, only the sign of the change matters.
A positive value opens it fully, a negative value closes it fully, and zero leaves it as it is.
The next turn starts once the robot is at rest.
A response without a valid JSON action ends the rollout as a failure.

\textbf{Context and length.}
During training, the thinking, the actions, and the images of all earlier turns stay in the context.
The truncation length $D$ counts everything after the first prompt, which includes the generated tokens and the observations of later turns.
There is no separate limit on a single turn.

\textbf{Prompt.}
The system prompt is that of PEAR, for atomic tasks and full tasks alike, and only the instruction at its end changes.
LIBERO's images are rotated by 180 degrees, so the words ``left'' and ``right'' in an instruction are swapped to match what the policy sees.
A real turn of \methodname{} on LIBERO-Object looks as follows, with the two images replaced by their names.

\vspace{4pt}
\hrule
\begingroup
\footnotesize
\begin{verbatim}
[user]
{"arm": {"x": 60.9, "y": 21.7, "z": 20.7, "roll": 3.14, "pitch": 0.05, "yaw": 0.01},
 "gripper": {"width": 6.3}}

The current camera frames follow. End your response with one json block containing the
next action.
[agentview] <image>  [wrist] <image>

[assistant]
<think>
Wrist image: basket is basically centered, maybe slightly below center. Center of basket
opening ~ (240, 250) -- essentially dead center (maybe a hair down/right). z=20.7 cm ~
basket rim height. Good: continue lowering into the basket.

Lower another ~10 cm (z->10.7), tiny alignment: center is fine. Lower z by 10.
</think>

Right above the basket now (basket opening centered in wrist image), z=20.7 cm ~ basket
rim height. Continue descending into the basket:
```json
{"arm": {"x": 0.0, "y": 0.5, "z": -10.0, "roll": 0.0, "pitch": 0.0, "yaw": 0.0},
 "gripper": {"width": 0.0}}
```
\end{verbatim}
\endgroup
\hrule
\vspace{6pt}

\subsection{RL Algorithm}
\label{app:rl}

\textbf{Groups.}
All stages use the same algorithm as PEAR.
A group consists of eight rollouts from one start state, and the start states are drawn in random order, with every state used once before any is used again.
Groups in which all rollouts succeed or all fail are discarded, and generation continues until 128 useful groups, or 1,024 rollouts, are ready.

\textbf{Update.}
The advantage of rollout $i$ is its reward normalized within its group,
\begin{equation}
  A_i = \frac{r_i - \mathrm{mean}(r)}{\mathrm{std}(r) + 10^{-6}},
\end{equation}
where $r_i$ includes the discount of TAR.
With TAR, a negative advantage of a successful rollout is set to zero.
Each step makes one pass over the batch and one optimizer step on the policy gradient loss
\begin{equation}
  \mathcal{L} = -\frac{1}{M} \sum_{i} \sum_{t} A_i \left( \log \pi_\theta(y_{i,t}) - c_{i,t} \right),
\end{equation}
where $y_{i,t}$ are the generated tokens, $M$ is their number in the batch, and every token has the same weight.
The term $c_{i,t}$ is score centering~\citep{marek2026score}, which reduces the effect of the mismatch between the policy that generated the rollout and the policy being updated.
There is no KL penalty, no entropy bonus, and no clipping of the probability ratio.

\subsection{Hyperparameters}
\label{app:hyper}

\Cref{tab:hyper} lists the settings shared by all runs, and \cref{tab:stages} those of each stage.
The run without TAR in \cref{fig:tar_curves} uses the settings of the first stage, except for the binary reward and $D = 160$k.

\begin{table}[h]
  \centering
  \caption{Settings shared by all training runs.}
  \label{tab:hyper}
  \small
  \renewcommand{\arraystretch}{1.08}
  \begin{tabular}{llll}
    \toprule
    \textbf{Setting} & \textbf{Value} & \textbf{Setting} & \textbf{Value} \\
    \midrule
    Base model & Qwen3.8-27B & Rollouts per group & 8 \\
    Trained parameters & All, with the vision encoder & Useful groups per step & 128 \\
    Optimizer & AdamW, $\beta = (0.9, 0.999)$ & Optimizer steps per batch & 1 \\
    Learning rate & $10^{-6}$, constant, no warmup & Sampling temperature & 1.0 \\
    Weight decay & 0.01 & Top-$p$, top-$k$ & 1.0, none \\
    Gradient clipping & Norm of 1.0 & Tokens for score centering & 32 most likely \\
    Precision of weights & 32-bit in training, 16-bit in generation & Maximum age of a rollout & 4 updates \\
    \bottomrule
  \end{tabular}
\end{table}

\begin{table}[h]
  \centering
  \caption{Settings of each training stage, and of our run of PEAR's recipe. Hours are approximate.}
  \label{tab:stages}
  \small
  \renewcommand{\arraystretch}{1.08}
  \setlength{\tabcolsep}{5pt}
  \begin{tabular}{lccccc}
    \toprule
    & \multicolumn{3}{c}{\textbf{\methodname{}}} & \multicolumn{2}{c}{\textbf{PEAR's recipe on our hardware}} \\
    \cmidrule(lr){2-4} \cmidrule(l){5-6}
    & \textbf{Stage 1} & \textbf{Stage 2} & \textbf{Stage 3} & \textbf{Stage 1} & \textbf{Stage 2} \\
    \midrule
    Training tasks & Atomic tasks & Full tasks & Full tasks & Full tasks & Full tasks \\
    Suites & All four & Spatial, Object, Goal & All four & Spatial, Object, Goal & All four \\
    Start states & 12,492 & 1,500 & 2,000 & 1,500 & 2,000 \\
    Initial weights & Base model & Stage 1 & Stage 2 & Base model & Stage 1 \\
    Reward & TAR & TAR & TAR & Binary & Binary \\
    Allowances $a_1$, $a$ & 3.5k, 1k & 3.5k, 1k & 3.5k, 1k & -- & -- \\
    Discount scale $s$ & 8k & 16k & 16k & -- & -- \\
    Truncation length $D$ & 32k & 48k & 64k & 160k & 160k \\
    Maximum turns & 10 & No limit & No limit & No limit & No limit \\
    Rollouts in parallel & 768 & 384 & 384 & 288 & 288 \\
    Training steps & 195 & 93 & 105 & 19 & 28 \\
    B200 GPU-hours & 768 & 768 & 1,536 & 1,536 & 1,536 \\
    \bottomrule
  \end{tabular}
\end{table}

\subsection{Training Stages}
\label{app:stages}

\textbf{Our stages.}
Each stage starts from the final weights of the previous one, with a new optimizer state.
The first stage trains on all atomic tasks together, without ordering them by difficulty.
The other two start from LIBERO's 50 initial states of each task, and a full task ends when LIBERO's success condition holds or at the step limit of its suite (\cref{tab:benchmarks}).
Full-task rollouts take about twice as many turns as those of atomic tasks, so $D$ and $s$ are larger.

\textbf{PEAR's recipe on our hardware.}
The analysis of PEAR's early training and the comparison at the same training cost use one run of PEAR's released recipe on our 16 B200s.
PEAR's second stage has a truncation length of 256k, which does not fit in our GPU memory, so we keep 160k.
Fewer rollouts run in parallel than in our stages, since their longer contexts take more GPU memory.
The run takes 196 hours, about as long as our three stages together.

\subsection{Infrastructure}
\label{app:infra}

\textbf{Hardware.}
All runs use 16 B200 GPUs on two nodes.
Four GPUs train the policy with FSDP and sequence parallelism.
The other twelve generate rollouts with six vLLM servers, each on two GPUs.
The simulators run on the CPUs of the same nodes, with 80 in parallel for atomic tasks and about 100 for full tasks.

\textbf{Asynchronous generation.}
Generation does not wait for the update.
New rollouts are generated while the policy is being updated, and the new weights are sent to the servers after every step.
A rollout that is under way then continues with the new weights.
A group that is more than four updates old is dropped.

\textbf{Memory.}
A full-task rollout contains dozens of images, and a whole batch does not fit in the memory of one node.
We therefore split the batch into 8 parts in the second stage and 16 in the third, and accumulate their gradients before the optimizer step.
This gives the same update as the whole batch.

\section{Evaluation Details}
\label{app:eval}

\subsection{Models and Common Settings}
\label{app:evalsettings}

\textbf{Models.}
PEAR is the checkpoint that its authors release for training on LIBERO only.
For \methodname{}, we use the checkpoint after step 101 of the third stage, which has the highest success rate on training rollouts, 76.3\% in the step that follows it.
The other three benchmarks play no part in this choice, and only this checkpoint is evaluated on them.

\textbf{Sampling and limits.}
All models use the interface of training, a temperature of 1, and a top-$p$ of 0.95.
They have at most 256k tokens per episode, counted as the truncation length is in training, and no limit on the number of turns or on the length of a turn.
Each episode is run once, and the policy receives no feedback about success.
The context keeps the full history unless ACD is applied.

\textbf{End of an episode.}
An episode succeeds when the benchmark's own success condition holds.
It fails when it reaches the step limit or the time limit of the benchmark, when it uses up its tokens, or when a response contains no valid action.
Thinking does not count toward the step limit or the time limit, since the simulator waits for the policy.

\subsection{Benchmarks}
\label{app:benchmarks}

\Cref{tab:benchmarks} summarizes the four benchmarks.

\begin{table}[h]
  \centering
  \caption{The four benchmarks. Step limits are in control steps, for Spatial, Object, Goal, and Long.}
  \label{tab:benchmarks}
  \small
  \renewcommand{\arraystretch}{1.08}
  \begin{tabular}{llrrrll}
    \toprule
    \textbf{Benchmark} & \textbf{Simulator} & \textbf{Tasks} & \textbf{Episodes per task} & \textbf{Episodes} & \textbf{Limit} & \textbf{Images} \\
    \midrule
    LIBERO & MuJoCo & 40 & 50 & 2,000 & 220, 280, 300, 520 steps & $512 \times 512$ \\
    LIBERO-PRO & MuJoCo & 160 & 50 & 8,000 & 220, 280, 300, 520 steps & $512 \times 512$ \\
    LIBERO-Plus & MuJoCo & 10,030 & 1 & 10,030 & 220, 280, 300, 520 steps & $512 \times 512$ \\
    RoboLab-120 & Isaac Sim & 120 & 10 & 1,200 & 20 to 300 seconds & $640 \times 360$ \\
    \bottomrule
  \end{tabular}
\end{table}

\textbf{LIBERO.}
Each task runs from the 50 initial states that LIBERO provides, after the objects settle for 10 control steps, at a control frequency of 20\,Hz.

\textbf{LIBERO-PRO.}
Each of the four types of perturbation in \cref{tab:perturb} is applied to all 40 tasks with 50 initial states.

\textbf{LIBERO-Plus.}
We run each of the 10,030 variants once, 2,402 for Spatial, 2,518 for Object, 2,591 for Goal, and 2,519 for Long.
When a variant moves the fixed camera so far that the axis directions in the prompt no longer hold, the prompt leaves them out, as in PEAR's evaluation.

\textbf{RoboLab-120.}
The robot is a Franka arm with a Robotiq 2F-85 gripper, seen by a camera over its shoulder and one on its wrist, and only their description in the system prompt changes.
We use the default instruction of each task and the time limits of the benchmark, with a median of 60 seconds of simulated time.
The benchmark labels 64 tasks as simple, 39 as moderate, and 17 as complex.
It also marks the skills that a task needs, visual for 84 tasks, relational for 42, and procedural for 34, and a task can need more than one.

\subsection{Metrics}
\label{app:metrics}

\textbf{Success rate.}
On LIBERO and LIBERO-PRO, all suites have the same number of episodes, so the average over episodes equals the average over suites.
On LIBERO-Plus, the average is taken over variants.
For differences between two models or two settings on these benchmarks, we pair the results on the same episodes and give one standard error.

\textbf{Token counts.}
The generated tokens of an episode include the thinking and the actions, and are averaged over all episodes, successful or not.
The context tokens of a turn are the length of the context from which it is generated, including images.
The recomputed tokens are the part of this context that the prefix cache of the inference engine does not hold when the turn starts.
Both are averaged over all turns.

\textbf{Latency per action.}
We measure the speed of 11.3\,ms per token on one B200 with a single request at a time, by replaying 588 turns from 26 LIBERO episodes.
It hardly depends on the length of the context, with averages between 11.2 and 11.4\,ms over contexts from 1k to 59k tokens.

\textbf{Training rollouts.}
The success rates in \cref{fig:training,fig:equal-compute} are those of all generated rollouts, including the groups that are discarded.
They are first averaged within each task and then over tasks.

\textbf{Analysis of PEAR's training.}
This analysis uses the first stage of our run of PEAR's recipe, and reports its first step unless another step is given.
The 12\% of useful rollouts comes from this run, and the 40\% from the first step of our first stage.
An object counts as lifted when something stops the closing gripper, which then rises by at least 5\,cm.
The ratio of 1.6 between the longest and the shortest successful rollout of a group is the median over the 667 groups of this run with at least two successes.

\textbf{Episodes at the token limit.}
A LIBERO episode counts as reaching the 256k-token limit when its context exceeds 250k.

\section{Method Details}
\label{app:method}

\subsection{Splitting Demonstrations into Atomic Tasks}
\label{app:atomic}

LIBERO provides 50 human demonstrations for each of its 40 tasks.
We split them in five steps.

\textbf{Step 1: list the subtasks of each task.}
LIBERO defines the success of a task by one or more goal conditions, such as an object being in the basket or a drawer being open.
Each condition gives one subtask or two.
Moving an object gives two, grasping it and placing it.
Any other condition gives one, such as opening a drawer, turning on the stove, or pushing the plate.
\Cref{tab:subtasks} lists the subtasks of all 40 tasks.
One of them is not part of LIBERO's success condition, the opening of the drawer in which Goal 3 places the bowl, and we add it because the instruction asks for it.

\begin{table}[h]
  \centering
  \caption{How the 40 LIBERO tasks split into atomic tasks, separated by semicolons. Tasks are numbered as in LIBERO, from 0.}
  \label{tab:subtasks}
  \small
  \renewcommand{\arraystretch}{1.06}
  \setlength{\tabcolsep}{4pt}
  \begin{tabular}{llr}
    \toprule
    \textbf{Task} & \textbf{Atomic tasks, in order} & \textbf{Start states} \\
    \midrule
    Spatial 0--9 & grasp the black bowl at the described location; place it on the plate & 2,792 \\
    Object 0--9 & grasp the named object; place it in the basket & 2,875 \\
    \midrule
    Goal 0 & open the middle drawer & 143 \\
    Goal 1 & grasp the bowl; place it on the stove & 284 \\
    Goal 2 & grasp the wine bottle; place it on top of the cabinet & 281 \\
    Goal 3 & open the top drawer; grasp the bowl; place it in the top drawer & 374 \\
    Goal 4 & grasp the bowl; place it on top of the cabinet & 294 \\
    Goal 5 & push the plate to the front of the stove & 135 \\
    Goal 6 & grasp the cream cheese; place it in the bowl & 282 \\
    Goal 7 & turn on the stove & 142 \\
    Goal 8 & grasp the bowl; place it on the plate & 284 \\
    Goal 9 & grasp the wine bottle; place it on the rack & 209 \\
    \midrule
    Long 0 & grasp the alphabet soup; place it in the basket; grasp the tomato sauce; place it in the basket & 541 \\
    Long 1 & grasp the cream cheese box; place it in the basket; grasp the butter; place it in the basket & 540 \\
    Long 2 & turn on the stove; grasp the moka pot; place it on the stove & 383 \\
    Long 3 & grasp the black bowl; place it in the bottom drawer; close the drawer & 378 \\
    Long 4 & grasp the white mug; place it on the left plate; grasp the yellow and white mug; place it on the right plate & 520 \\
    Long 5 & grasp the book; place it in the back compartment of the caddy & 239 \\
    Long 6 & grasp the white mug; place it on the plate; grasp the chocolate pudding; place it to the right of the plate & 412 \\
    Long 7 & grasp the alphabet soup; place it in the basket; grasp the cream cheese box; place it in the basket & 541 \\
    Long 8 & grasp a moka pot; place it on the stove; grasp the other moka pot; place it on the stove & 470 \\
    Long 9 & grasp the yellow and white mug; place it in the microwave; close the microwave & 373 \\
    \bottomrule
  \end{tabular}
\end{table}

\textbf{Step 2: find when each subtask starts and ends.}
We restore every recorded state of a demonstration in the simulator and read which goal conditions are true and which objects are held.
An object counts as held when the gripper is closed, the object is at least 2\,cm above its initial height, and it is within 20\,cm of the gripper.
A goal condition is met at the moment from which it stays true until the end of the demonstration.
The last period in which an object is held before its condition is met divides grasping from placing, and earlier periods are failed attempts of the human.
Grasping ends when the fingers have settled at the start of this period, and placing ends when the gripper opens.
The next subtask starts once the condition is met and, after a placement, the fingers have settled.

\textbf{Step 3: choose start states.}
\Cref{tab:kinds} lists where the start states lie in a subtask.
Starts near the end of a subtask are easier, and those at its beginning ask for all of it.
We also add LIBERO's 2,000 initial states, each with its task's first subtask.

\begin{table}[!t]
  \centering
  \caption{The 12,492 start states by their position in a subtask, with the median number of demonstration steps left to its end.}
  \label{tab:kinds}
  \small
  \renewcommand{\arraystretch}{1.06}
  \begin{tabular}{llrr}
    \toprule
    \textbf{Atomic task} & \textbf{Start state} & \textbf{Number} & \textbf{Steps left} \\
    \midrule
    Grasping & LIBERO's initial state & 1,750 & -- \\
    & Beginning of the subtask & 2,064 & 51 \\
    & Halfway to the closing of the gripper & 2,058 & 26 \\
    \midrule
    Placing & Object just grasped & 2,064 & 56 \\
    & Object first 5\,cm above its initial height & 1,870 & 49 \\
    & Halfway from there to the release & 1,799 & 25 \\
    \midrule
    Other & LIBERO's initial state & 250 & -- \\
    & Beginning of the subtask & 319 & 85 \\
    & Halfway to the goal condition & 318 & 43 \\
    \bottomrule
  \end{tabular}
\end{table}

\textbf{Step 4: write the instruction.}
Each atomic task has its own instruction, and there are 62 different ones.
Grasping reads ``pick up the alphabet soup''.
Placing also says what the gripper holds, as in ``The alphabet soup is already in the gripper. Place it in the basket'', since the policy does not see the earlier turns.
Other subtasks use instructions such as ``open the top drawer of the cabinet''.
The instruction of the full task is not shown.

\textbf{Step 5: check every start state.}
The 2,000 demonstrations give 10,741 candidates.
We restore each of them in the simulator, let the scene rest for 10 control steps, and check two things.
The intended subtask must be the next one to do, which removes 100 candidates.
It must also be possible to complete, under the same success checks as in training, either by replaying the rest of the demonstration or by a scripted policy with at most 10 actions of the policy's own format.
This removes another 149 candidates and leaves 10,492 start states from 1,955 demonstrations.
The actions of the demonstrations are used only for this check and never for training.

\subsection{Judging an Atomic Task}
\label{app:judge}

An atomic task has a binary outcome, which the simulator decides without any learned model.
\Cref{tab:judge} gives the rules.
Grasping and placing have a single attempt, since the gripper action ends the rollout.

\begin{table}[!t]
  \centering
  \caption{When a rollout of an atomic task ends and when it succeeds.}
  \label{tab:judge}
  \small
  \renewcommand{\arraystretch}{1.08}
  \begin{tabularx}{\textwidth}{l>{\hsize=0.76\hsize}X>{\hsize=1.24\hsize}X}
    \toprule
    \textbf{Atomic task} & \textbf{The rollout ends when} & \textbf{It succeeds if} \\
    \midrule
    Grasping & the gripper closes for the first time & the hand is raised by 5\,cm and the named object rises with it by at least 2\,cm \\
    Placing, not the last subtask & the gripper opens & the goal condition holds after the scene has settled, and the object stays behind when the hand is raised by 5\,cm \\
    Placing, the last subtask & LIBERO's success condition holds or the gripper opens & LIBERO's success condition holds \\
    Other, not the last subtask & its goal condition holds & its goal condition holds \\
    Other, the last subtask & LIBERO's success condition holds & LIBERO's success condition holds \\
    \bottomrule
  \end{tabularx}
\end{table}

\textbf{How the check works.}
After the gripper action, the same actions are replayed in a fresh copy of the scene, which then settles for 10 control steps.
The simulator reads all goal conditions, raises the hand by 5\,cm without changing the gripper, and compares the heights of the objects before and after.
The policy does not see this check.

\textbf{What the check rules out.}
Only the object named in the instruction counts, so grasping another object fails.
When two identical objects fit the instruction, as with the two moka pots, either one counts.
A placement before the last subtask must be released, because the next subtask needs a free gripper.
Grasping and placing also fail if they undo an earlier subtask, for example by knocking a placed object off its target.

\textbf{Failures in every atomic task.}
A rollout receives a reward of 0 if it has not ended after 10 turns, reaches the truncation length or the step limit of the suite, or contains a response without a valid action.
There is no partial reward.

\subsection{Thinking Allowance Reward}
\label{app:tar}

\textbf{Allowance.}
The thinking length of a turn is the number of tokens before its first end-of-thinking tag, or all of its tokens if the tag is missing.
The allowances are medians over the successful rollouts of the first training step, rounded from 3,537 tokens over 554 first turns and 1,070 tokens over 1,433 later turns.

\textbf{Truncation.}
A truncated rollout receives 0.
With the truncation lengths in \cref{tab:stages}, this happens to 1.1\%, 1.0\%, and 0.6\% of the rollouts in our three stages.

\textbf{Interaction with GRPO.}
Groups are filtered by the original binary outcome before the discount is applied, so the success rates and the shares of useful rollouts are comparable with and without TAR.
Since GRPO normalizes the rewards within a group, the discount matters only in groups with at least two successes, where it favors the one with less excess thinking.

\subsection{Action-aware Context Dropping}
\label{app:acd}

A turn counts as a gripper action when it changes the gripper width by at least 1\,cm.
ACD keeps the first turn, the turn of the last gripper action, and all turns after it.
From every other earlier turn, it removes the thinking and the camera frames and keeps the action and the robot state.
The system prompt and the task instruction always stay, and the limit of 256k tokens per episode still counts the full history.
The rule and its threshold are the same for both models and all four benchmarks, and it needs no extra model call.

\section{More Results}
\label{app:results}

\subsection{Context Dropping by Suite}
\label{app:context}

\textbf{PEAR.}
\Cref{tab:context_full} gives the results of the context study by suite and adds a window of two turns.
The full history reaches 73.4\% in this evaluation, close to the 74.4\% that PEAR reports.
Paired over the episodes, the difference between two settings has a standard error of about 0.8 points over all suites and about 2 points on LIBERO-Long.
ACD recomputes half as many tokens as a window of two turns at a similar success rate, although its context is longer.

\begin{table}[!ht]
  \centering
  \caption{PEAR by suite when the context keeps the thinking and frames of only some earlier turns. Tokens are averaged over all suites.}
  \label{tab:context_full}
  \small
  \renewcommand{\arraystretch}{1.08}
  \begin{tabular}{clccccccc}
    \toprule
    \multicolumn{2}{l}{\textbf{Earlier turns kept}} & \multicolumn{5}{c}{\textbf{Success (\%)}} & \multicolumn{2}{c}{\textbf{Tokens per turn}} \\
    \cmidrule(r){1-2} \cmidrule(lr){3-7} \cmidrule(l){8-9}
    \textbf{First} & \textbf{Recent} & \textbf{Spatial} & \textbf{Object} & \textbf{Goal} & \textbf{Long} & \textbf{All} & \textbf{Context} & \textbf{Recomputed} \\
    \midrule
    -- & None & 40.6 & 65.6 & 42.2 & \phantom{0}4.2 & 38.1 & \phantom{0}2.9k & \phantom{0}1.1k \\
    \checkmark & None & 76.8 & 95.2 & 55.8 & 32.8 & 65.1 & \phantom{0}6.6k & \phantom{0}1.1k \\
    \checkmark & Last turn & 80.4 & 98.0 & 56.8 & 45.6 & 70.2 & 10.1k & \phantom{0}4.7k \\
    \checkmark & Last 2 turns & 84.4 & 97.8 & 60.2 & 49.2 & 72.9 & 13.2k & \phantom{0}7.9k \\
    \checkmark & Last 4 turns & 83.4 & 97.0 & 58.8 & 50.4 & 72.4 & 19.5k & 13.7k \\
    \checkmark & ACD without the gripper turn & 86.8 & 96.8 & 58.2 & 43.0 & 71.2 & 24.7k & \phantom{0}3.3k \\
    \rowcolor{oursrow}
    \checkmark & Action-aware (\textbf{ACD}) & 86.0 & 98.6 & 59.4 & 48.2 & 73.0 & 26.9k & \phantom{0}3.8k \\
    \checkmark & All & 85.6 & 97.2 & 57.4 & 53.4 & 73.4 & 44.9k & \phantom{0}3.9k \\
    \bottomrule
  \end{tabular}
\end{table}

\textbf{\methodname{}.}
On the same 2,000 episodes, ACD changes the success rate by $-0.35 \pm 0.73$ points.
On LIBERO-Long, ACD loses 5.2 points on PEAR, while \methodname{} keeps its success (52.0\% to 53.0\%).

\subsection{Results by Type of Perturbation}
\label{app:perturb}

\Cref{tab:perturb} gives the success rates on LIBERO-PRO and LIBERO-Plus for each type of perturbation.

\begin{table}[!ht]
  \centering
  \caption{Success by type of perturbation. Difference is \methodname{} minus PEAR in points, with one standard error over paired episodes.}
  \label{tab:perturb}
  \small
  \setlength{\tabcolsep}{5.5pt}
  \renewcommand{\arraystretch}{1.08}
  \begin{tabular}{lllrccr}
    \toprule
    & & & & \multicolumn{2}{c}{\textbf{Success (\%)}} & \\
    \cmidrule(lr){5-6}
    \textbf{Benchmark} & \textbf{Perturbation} & \textbf{What changes} & \textbf{Episodes} & \textbf{PEAR} & \textbf{\methodname{}} & \textbf{Difference} \\
    \midrule
    \textbf{LIBERO-PRO} & Task & A different goal in the same scene & 2,000 & 56.5 & 63.0 & $+$6.6 $\pm$ 1.1 \\
     & Object & Different object appearances & 2,000 & 59.8 & 59.7 & $-$0.1 $\pm$ 0.9 \\
     & Position & Two objects exchange their initial positions & 2,000 & 56.8 & 56.7 & $-$0.1 $\pm$ 1.1 \\
     & Instruction & A paraphrased instruction & 2,000 & 74.2 & 73.7 & $-$0.5 $\pm$ 0.8 \\
    & \textbf{All} &  & 8,000 & 61.8 & 63.3 & $+$1.5 $\pm$ 0.5 \\
    \midrule
    \textbf{LIBERO-Plus} & Robot & Initial pose of the arm & 1,550 & 35.9 & 42.9 & $+$7.0 $\pm$ 1.3 \\
     & Light & Intensity, direction, color, and shadows & 1,142 & 66.1 & 71.5 & $+$5.3 $\pm$ 1.2 \\
     & Noise & Photometric distortion and image degradation & 1,601 & 58.1 & 63.0 & $+$4.9 $\pm$ 1.2 \\
     & Background & Textures of the scene and its surfaces & 1,076 & 68.7 & 73.2 & $+$4.6 $\pm$ 1.2 \\
     & Instruction & A rewritten instruction & 1,537 & 67.1 & 70.3 & $+$3.2 $\pm$ 1.0 \\
     & Camera & Position, orientation, and field of view & 1,599 & 67.0 & 69.8 & $+$2.8 $\pm$ 1.1 \\
     & Layout & Added objects and a displaced target object & 1,525 & 66.1 & 67.2 & $+$1.1 $\pm$ 1.0 \\
    & \textbf{All} &  & 10,030 & 60.7 & 64.8 & $+$4.1 $\pm$ 0.4 \\
    \bottomrule
  \end{tabular}
\end{table}

On LIBERO-PRO, the advantage of \methodname{} comes from the task perturbation, which keeps the scene but asks for a different goal.
On the other three types, the difference is within one standard error.
On LIBERO-Plus, \methodname{} is ahead on all seven types, and the lead is more than two standard errors on every type except the object layout.
Both models find a new initial pose of the robot the hardest.